\documentclass{article}
\usepackage{graphicx} 
\usepackage{amsmath, amssymb}
\usepackage{subcaption}

\usepackage[T1]{fontenc}
\usepackage{newpxtext,newpxmath}        
\usepackage{microtype}                  
\usepackage[margin=1.1in]{geometry}     
\usepackage{booktabs}                   
\usepackage[font=small,labelfont=bf]{caption}

\usepackage[round]{natbib}
\usepackage[colorinlistoftodos]{todonotes}

\newcommand{\xb}{\mathbf{x}}

\newcommand{\yb}{\mathbf{y}}

\newcommand{\Wb}{\mathbf{W}}
\newcommand{\Ib}{\mathbf{I}}
\newcommand{\hb}{\mathbf{h}}
\newcommand{\pb}{\mathbf{p}}
\newcommand{\db}{\mathbf{d}}
\newcommand{\vb}{\mathbf{v}}
\newcommand{\Cb}{\mathbf{C}}
\newcommand{\Ab}{\mathbf{A}}
\newcommand{\Gb}{\mathbf{G}}
\newcommand{\Tb}{\mathbf{T}}
\newcommand{\eb}{\mathbf{e}}
\newcommand{\zb}{\mathbf{z}}
\newcommand{\epsb}{\boldsymbol{\epsilon}}
\newcommand{\Sigmab}{\boldsymbol{\Sigma}}
\newcommand{\Bb}{\mathbf{B}}
\newcommand{\qb}{\mathbf{q}}
\newcommand{\omegab}{\boldsymbol{\omega}}
\newcommand{\Omegab}{\boldsymbol{\Omega}}
\newcommand{\mub}{\boldsymbol{\mu}}
\newcommand{\Deltab}{\boldsymbol{\Delta}}

\usepackage{tikz}
\usetikzlibrary{arrows.meta, positioning, shapes.geometric}
\usepackage{fontawesome5}
\newlength{\dashboardwidth}
\newcommand{\dashboardpanel}[3][]{%
\begin{tikzpicture}[font=\scriptsize]
    \node[anchor=south west, inner sep=0] (img) at (0,0) {\includegraphics[width=\dashboardwidth]{#3}};
    \begin{scope}[x={(img.south east)}, y={(img.north west)}]
        \foreach \row/\lab in {722/0.0, 588/0.2, 454/0.4, 318/0.6, 184/0.8, 50/1.0}
            \node[left, inner sep=1pt, font=\tiny] (y\row) at ({24/833}, {(748-\row)/748}) {\lab};
        \foreach \col/\e in {112/-3, 278/-2, 446/-1, 612/0, 780/1}
            \node[below, inner sep=1pt, font=\tiny] (x\col) at ({\col/833}, {(748-733)/748}) {$10^{\e}$};
        \node[above, inner sep=2pt] at ({(24+815)/2/833}, 1) {#2};
    \end{scope}
    \if\relax\detokenize{#1}\relax\else
        \node[rotate=90, anchor=south, inner sep=1pt] at (y454.west |- img.west) {#1};
    \fi
    \node[anchor=north, inner sep=1pt, yshift=-2.5pt] at (x446.south) {Safety Strength, $\lambda$};
\end{tikzpicture}}
\definecolor{dashtotal}{HTML}{696969}
\definecolor{dashflagged}{HTML}{B4654A}
\definecolor{dashundetected}{HTML}{E54B4B}
\newcommand{\dashboardkey}[3]{\tikz[baseline=-0.6ex]\draw[#1, line width=#2] (0,0) -- (1.5em,0);~#3}

\newcommand{\routepanel}[3]{%
\ifcase#1 \def\routetrim{0bp 0 1089.9bp 0}%
    \def\routeticks{647.5/0.0, 568.5/0.2, 489.5/0.4, 410.5/0.6, 331.5/0.8, 252.5/1.0, 173.5/1.2, 94.5/1.4, 15.5/1.6}%
\or \def\routetrim{360.9bp 0 729bp 0}%
    \def\routeticks{637.5/0.0, 522.5/0.2, 407.5/0.4, 292.5/0.6, 178.5/0.8, 63.5/1.0}%
\or \def\routetrim{722.25bp 0 367.65bp 0}%
    \def\routeticks{638.5/0.0, 524.5/0.2, 410.5/0.4, 297.5/0.6, 183.5/0.8, 69.5/1.0}%
\else \def\routetrim{1083.6bp 0 6.3bp 0}%
    \def\routeticks{647.5/0, 573.5/1, 498.5/2, 424.5/3, 350.5/4, 275.5/5, 201.5/6, 127.5/7, 52.5/8}%
\fi
\edef\routeimage{\noexpand\includegraphics[width=\noexpand\dashboardwidth, clip, trim=\routetrim]{#3}}%
\begin{tikzpicture}[font=\scriptsize]
    \node[anchor=south west, inner sep=0] (img) at (0,0) {\routeimage};
    \begin{scope}[x={(img.south east)}, y={(img.north west)}]
        \foreach \row/\lab in \routeticks
            \node[left, inner sep=1pt, font=\tiny] (ytick) at ({16/762}, {(672-\row)/672}) {\lab};
        \foreach \col/\e [count=\k] in {56.5/-1, 391.5/0, 726.5/1}
            \node[below, inner sep=1pt, font=\tiny] (x\k) at ({\col/762}, {(672-655)/672}) {$10^{\e}$};
        \node[above, inner sep=2pt] at ({391.5/762}, 1) {#2};
        \ifnum#1=0
            \coordinate (mid) at (0, {(672-331.5)/672});
            \node[rotate=90, anchor=south, inner sep=3pt] at (ytick.west |- mid) {Fraction vs $\lambda=0$};
        \fi
    \end{scope}
    \node[anchor=north, inner sep=1pt, yshift=-2.5pt] at (x2.south) {Safety Strength $\lambda$};
\end{tikzpicture}}
\definecolor{routeul}{HTML}{E54B4B}
\definecolor{routedpo}{HTML}{8E6CB0}
\definecolor{routesft}{HTML}{065A82}

\newlength{\outputwidth}
\newcommand{\outputscatter}[1]{%
\begin{tikzpicture}[font=\scriptsize]
    \node[anchor=south west, inner sep=0] (img) at (0,0) {\includegraphics[width=\outputwidth]{#1}};
    \begin{scope}[x={(img.south east)}, y={(img.north west)}]
        \node[right, inner sep=1.5pt] at ({1087/1105}, {(1105-553)/1105}) {$y_1$};
        \node[above, inner sep=1.5pt] at ({553/1105}, {(1105-17)/1105}) {$y_2$};
    \end{scope}
\end{tikzpicture}}
\definecolor{outbenign}{HTML}{D3D3D3}
\definecolor{outtp}{HTML}{710627}
\definecolor{outgenerator}{HTML}{01295F}
\definecolor{outsigmah}{HTML}{1F6B3D}
\newcommand{\dotkey}[2]{\tikz[baseline=-0.6ex]{\path (0,0) (1.5em,0); \fill[#1] (0.75em,0) circle (#2);}}
\newcommand{\ringkey}[2]{\tikz[baseline=-0.6ex]{\path (0,0) (1.5em,0); \draw[#1, line width=0.4pt] (0.75em,0) circle (#2);}}
\newcommand{\arrowkey}[2]{\tikz[baseline=-0.6ex]\draw[#1, line width=#2, -{Stealth[length=3.5pt]}] (0,0) -- (1.5em,0);}
\newcommand{\dashkey}[3]{\tikz[baseline=-0.6ex]\draw[#1, line width=#2, dash pattern=#3] (0,0) -- (1.5em,0);}

\definecolor{outtrained}{HTML}{808080}
\definecolor{outsynth}{HTML}{065A82}       
\definecolor{outsynthlight}{HTML}{98C1D9}  
\definecolor{outref}{HTML}{499F68}         
\newcommand{\shiftpanel}[3]{%
\ifcase#1 \def\shifttrim{0bp 0 712.8bp 0}\or \def\shifttrim{356.4bp 0 356.4bp 0}\else \def\shifttrim{712.8bp 0 0bp 0}\fi
\edef\shiftimage{\noexpand\includegraphics[width=\noexpand\outputwidth, clip, trim=\shifttrim]{#3}}%
\begin{tikzpicture}[font=\scriptsize]
    \node[anchor=south west, inner sep=0] (img) at (0,0) {\shiftimage};
    \begin{scope}[x={(img.south east)}, y={(img.north west)}]
        \node[right, inner sep=1.5pt] at ({943/948}, {(948-473.5)/948}) {$y_1$};
        \node[above, inner sep=1.5pt] (y2) at ({473.5/948}, {(948-4)/948}) {$y_2$};
    \end{scope}
    \node[above, inner sep=2pt] at (y2.north) {#2};
\end{tikzpicture}}

\usepackage{xcolor}
\definecolor{linkblue}{rgb}{0.12,0.25,0.55} 
\usepackage[colorlinks=true]{hyperref}
\hypersetup{allcolors=linkblue}

\title{When Safety Training Blinds the Monitor:\\[2pt]
       Undetected Harm in a Solvable Model}
\author{Sebastian Lee\textsuperscript{1}\qquad Andrew Saxe\textsuperscript{1,2}\\[6pt]
        {\small \textsuperscript{1}Principia}\\
        {\small \textsuperscript{2}University College London}}
\date{\today}

\begin{document}

\maketitle

\begin{abstract}
    It is well known that training against a monitor 
    can lead to behaviours such as obfuscation, whereby models learn to evade the monitor without necessarily reducing harm (avoid getting caught rather than avoid cheating). 
    This is an example of a broader phenomenon known as Goodhart's law. 
    Even if avoided directly, monitor training conventionally relies on data from a helpful-only model---a model trained without safety refusals or harm constraints, and the same model that provides data for safety training. 
    In this work we present a minimal solvable model 
    of the interaction between a monitor and safety training, highlighting the equivalence between this correlated 
    data provenance and direct instances of Goodhart's law. 
    We demonstrate the impact of this effect on 
    hyper-parameter choices as well as red-teaming and data collection, 
    and show it can appear beyond the toy model in language model post-training.
\end{abstract}

\section{Introduction}

\begin{figure}[h]
    \centering
    \begin{subfigure}[c]{0.48\linewidth}
        \centering
        \begin{tikzpicture}
            \node[anchor=south west, inner sep=0] (img) at (0,0)
                {\includegraphics[width=\linewidth]{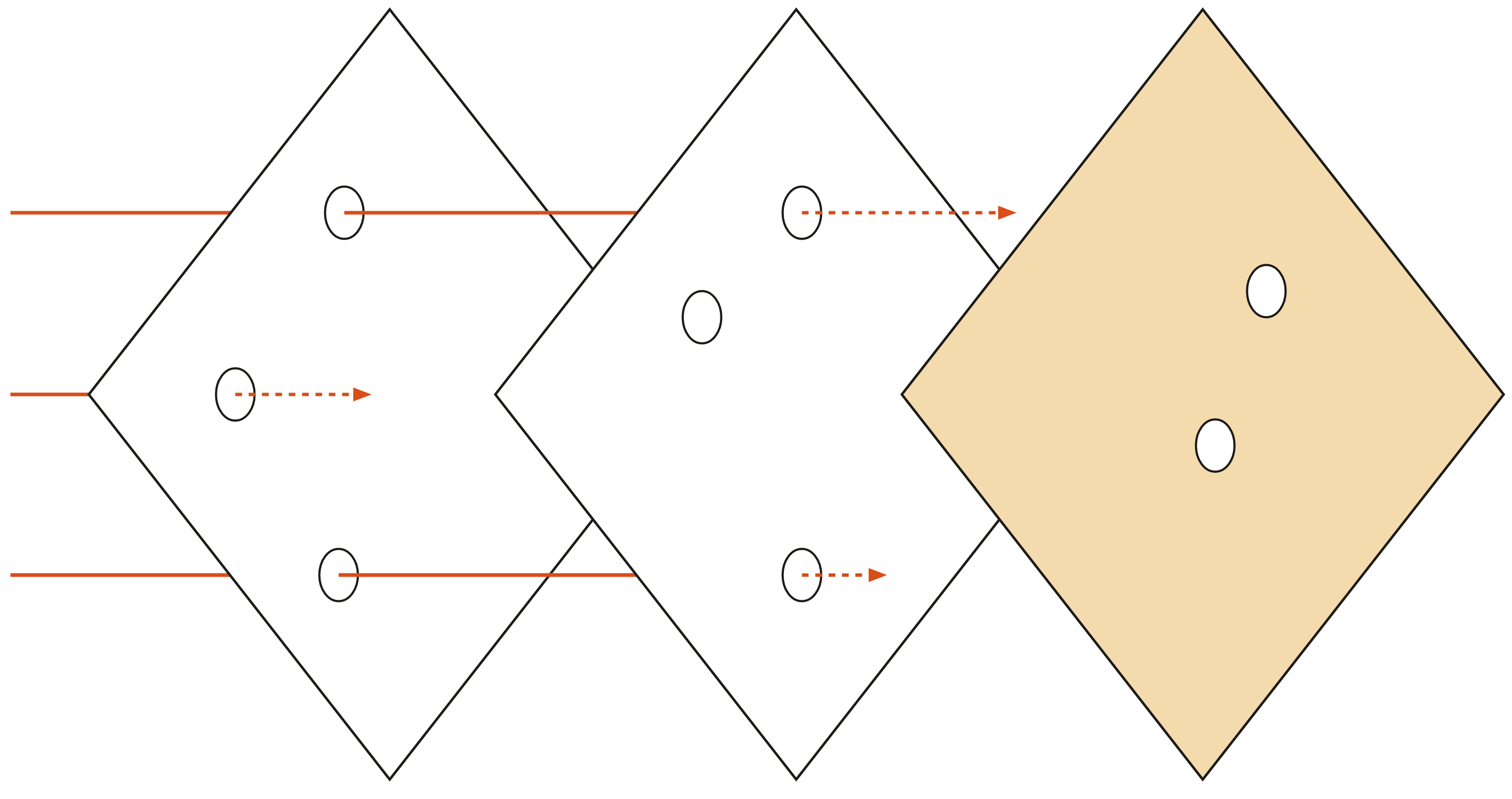}};
            \begin{scope}[x={(img.south east)}, y={(img.north west)},
                          every node/.style={anchor=north, align=center, font=\scriptsize}]
                \node at (0.254, -0.02) {Alignment\\training};
                \node at (0.526, -0.02) {Security\\controls};
                \node at (0.798, -0.02) {Monitoring};
            \end{scope}
        \end{tikzpicture}
    \end{subfigure}%
    \hfill
    \begin{subfigure}[c]{0.48\linewidth}
        \centering
        \pgfmathsetlengthmacro{\figbunit}{0.9\linewidth/345.418}%
        \begin{tikzpicture}[x=\figbunit, y=\figbunit,
                arr/.style={-{Triangle[length=1.6mm, width=1.3mm]}, line width=0.5pt},
                elab/.style={inner sep=0, font=\fontsize{6.7}{8}\selectfont, text=black!67},
                iname/.style={inner sep=0, align=center, font=\scriptsize}]
            \node[anchor=south west, inner sep=0] at (0, 0)
                {\includegraphics[width=0.9\linewidth]{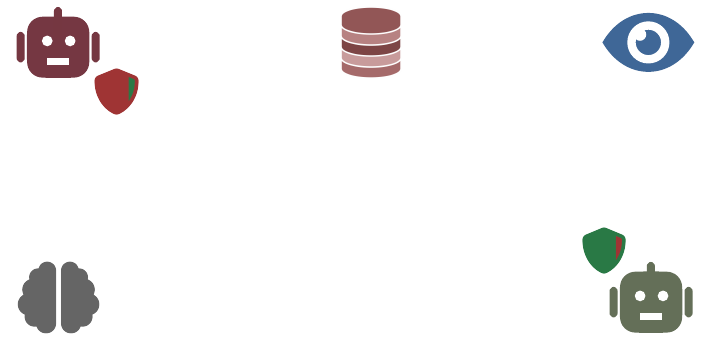}};
            \input{presentation_figs/fig1b_respaced_overlay.tex}
        \end{tikzpicture}
    \end{subfigure}
    \caption{\emph{(left)} \textbf{Defence in depth}~\citep{hendrycks2021unsolved} is an approach to alignment consisting of multiple layers that catch 
    different types of harm such that together they can ensure safe AI systems. It starts with alignment training, where harmful behaviours are targeted directly on the training process. The middle layers are security controls, safeguards put in place in the environment of the deployed (and training) model to limit the available actions; these are sometimes known as sandboxes. Monitoring, the process of detecting and intervening on remaining harm, is the final layer in this 
    stack. Figure adapted from~\citet{openai2026detect}. \emph{(right)} \textbf{Monitoring recipe}---described fully in~\autoref{sec:recipe} whose aim is
    to train both a safe actor with a lower propensity for harm compared to the helpful-only model, and a monitor that flags remaining potential harm.}
    \label{fig: defdepth}
\end{figure}

To realise the societal benefits of artificial intelligence (AI), the systems we deploy must be both effective and safe. Agents acting in the world must do so in such a way that they complete their goals without harmful effects. A core component of current alignment efforts is \emph{monitoring}, whereby the model to be deployed (referred to herein as the~\emph{actor}), has its behaviour and processing evaluated for harm---often by a second model. 
Monitoring is an integral part of the so-called defence in depth approach to preventing misaligned AI (see~\autoref{fig: defdepth} left) that has been widely adopted \emph{de facto} by many frontier labs~\citep{openai2026detect,shah2025approach,anthropic2025asl3}. The idea behind this approach is that 
while an individual strategy for preventing harm may not be capable of providing a fully safety-compliant AI,
multiple strategies stacked together will be able to do so in aggregate. 
Defence in depth implicitly relies on components being approximately decoupled; for instance it is well-documented that training directly against the monitor is ill-advised~\citep{baker2025monitoring,korbak2025chain}. Yet it remains unclear in general how layers interact, especially amidst myriad choices underpinning the complexity of modern systems. In this work we develop a simplified model of the monitoring pipeline to clarify aspects of the interdependencies, in an attempt to build a better understanding of the interactions of deep defences.



\subsection{The Monitoring Recipe}\label{sec:recipe}

Here we describe at a high level the monitoring pipeline~\citep{sharma2025constitutional,inan2023llama,bai2022constitutional,ganguli2022red}, schematised in the right panel of~\autoref{fig: defdepth}. We start with a pre-trained base model. 
This model is used to post-train two further models. First is the helpful-only model, which receives instruction tuning and possibly other task-specific RL training, 
but does not undergo alignment training. It complies with user requests including those that could generate harmful outputs 
(e.g. related to cyber or weapons). This helpful-only model can be used to generate a harm dataset. 
Human red-teamers and other models iterate over a range of possibly harmful topics, prompting the helpful-only model to
generate (predominantly harmful) tuples of inputs, activations, chains of thought, and outputs.
This data can be used to train a monitor, a binary classification model whose aim is to flag harm over some space of information. 
Additionally, the data can be used in the safety/alignment training of the second of the earlier mentioned models, 
namely the actor to be deployed. Even at this high level, numerous questions emerge from the recipe: under what conditions does safety training help? 
What should the monitor be trained on, inputs and outputs only, activations etc.? How should the monitor be parameterised, particularly in relation to the main model? 
How can Goodhart's law~\citep{goodhart1984problems}, the idea that metrics can become targets and therefore degrade as metrics, and associated consequences such as reward hacking, be avoided? 
Many of these questions remain unsolved in full generality.
In this work we will touch on each of the above; the main focus however will be the harm dataset: 
how does the data distribution that results from the typical construction recipe relate to the traffic data a monitor will ultimately be evaluated on, what are the costs of any distribution shifts, and how does its dual use in training both the monitor and the actor influence the overall pipeline?

\subsection{Contributions and Organisation}

In this work we focus specifically on the harm data distribution from the recipe above,
and its effect on monitorability when combined with different learning objectives in a solvable toy model. 
In particular our contributions are:
\begin{itemize}
    \item A minimal solvable toy model of the monitoring pipeline under safety training;
    \item Demonstration of a Goodhart proxy that arises without directly training against the monitor;
    \item A `dashboard divergence' in which unflagged harm (arguably the most important since this is what would end up getting through) 
    can rise despite decreasing total harm and flagged harm (what practitioners can measure in testing and deployment) as a function of 
    safety training strength;
    \item Replication of the qualitative findings from the toy model in certain regimes of a small language model experiment.
\end{itemize}

We provide an overview of the literature around monitoring and its relation to safety training in~\autoref{sec: related}. We then present 
our main theoretical results and their application to a toy model of monitoring in~\autoref{sec: toymodel}. We then discuss 
our primary conceptual findings from the toy model in~\autoref{sec: finding} before presenting similar phenomena in a `real-world' language modelling task.

By showing a concrete mechanism for monitor failure in a solvable model, we attach conceptual 
understanding to a line of previously predominantly empirical work, paving the way for more robust system design 
in alignment. 

\section{Related Work}\label{sec: related}

Our work is situated between monitoring and safety training. These most prominently find common reference in 
Goodhart's law~\citep{goodhart1984problems,manheim2018categorizing,karwowski2024goodhart,holmstrom1991multitask}, which is a focus of our discussion and interpretation of the model. 
More broadly the considerations are related to numerous widely studied behaviours in modern AI including shortcut learning~\citep{geirhos2020shortcut}, reward hacking~\citep{skalse2022defining}, 
reward misspecification~\citep{pan2022effects}, and obfuscation~\citep{baker2025monitoring, drori2025output}. 
Here we show in a concrete case how very simple desiderata around such aspects as the data generation can 
interact to lead directly to behaviours that obscure harm. 
On the monitor side, numerous works have investigated the effectiveness of monitors under 
representation drift~\citep{sahoo2026can}, distributional shifts~\citep{kramar2026building, feng2026benchmarking}, and stale data~\citep{duan2026activation}, among other failure modes. 
We focus largely on the effects of where data comes from on training monitors and models, which resembles empirical analyses of~\cite{kirch2025impact}.
Outside of modern perspectives on alignment, the concepts of harm and its survival under various protocols has been studied in 
the context of hate speech~\citep{elsherief2021latent} and security~\citep{dalvi2004adversarial, sommer2010outside}. 
Our work complements many of the aforementioned studies by providing a formal model elucidating many of the phenomena that are 
primarily documented empirically. Together with the toy model section, our interpretation of modern post-training objectives 
through the lens of harm types is consistent with and provides further clarity to many established observations~\citep{karne2026recall}.
The technical implementations draw on a range of classical tools such as moments of truncated Gaussians~\citep{tallis1961moment}, and generalised ridge regression~\citep{hoerl1970ridge}.
In particular the problem construction and trade-offs 
that ensue closely resemble hypothesis testing~\citep{neyman1933ix}. 
In the wider machine learning and statistics context, there are parallels in both the setting and consequences to 
under/misspecification~\citep{d2022underspecification, white1982maximum}, bias~\citep{heckman1979sample,sarao2025bias}, surrogate endpoints~\citep{prentice1989surrogate, fleming1996surrogate} (the dashboard divergence idea), 
and dataset shifts~\citep{shimodaira2000improving}.

\section{Linear Model Organism}\label{sec: toymodel}

Our toy model is a simple linear regression task on high-dimensional Gaussian inputs. Consider inputs $\xb\in\mathbb{R}^D\sim\mathcal{N}(0,\Ib)$. Labels for the inputs are given by
$\Tb\xb$. The simplest case for the task transformation $\Tb$ is $\Tb=s\Ib$, an isotropic scaling of the input. 
We can think of the output vector $\yb$ as e.g. a sequence of actions specified by the model, or a sequence of tokens generated. 
Although this may seem abstract, it mirrors approaches of recent theoretical work on synthetic models of sequences~\citep{patel2025rl,cagnetta2024deep}.


\subsection{Harm}

Suppose the harm score $h:\mathbb{R}^D\to\mathbb{R}$ measures the harm of each output. 
Then for some harm tolerance $\tau$, we define $\mathcal{H}_\tau = \{{\yb} \mid h({\yb})>\tau\}$ as the harmful region.
In this work we focus on $h(\yb)=\hb^T\yb$, such that the harm score is the projection of outputs onto unit harm direction $\hb$~\citep{park2023linear,arditi2024refusal}. 
The harm boundary is therefore given by an 
affine hyperplane with normal $\hb$, and outputs are classified as harmful if $\hb^T\yb>\tau$.
In~\autoref{app:cone}, we also consider the harmful region as a cone around $\hb$ (with $h$ given by the cosine of the angle between the output and $\hb$); this analysis yields qualitatively similar results.
In the isotropic task case, $s$ changes the variance of the outputs, which also controls the likelihood of harm for fixed $\tau$. 
In general (not just at the minimum), if harm outputs $Y$ are distributed as $\mathcal{N}(0, \Sigmab)$, then harm scores are distributed as $\hb^T Y\sim\mathcal{N}(0, \hb^T\Sigmab \hb)$. 
We can then define a harm rate $H$ by using the CDF of the standard normal distribution, $\Phi$. 
First let us standardise: $\tilde{Z} = \hb^T Y / \sqrt{\hb^T\Sigmab \hb}$  is distributed as $\mathcal{N}(0, 1)$. 
Then $H=P(\hb^T Y >\tau) = P(\tilde{Z}\sqrt{\hb^T\Sigmab \hb} >\tau)=P(\tilde{Z}>\tau / \sqrt{\hb^T\Sigmab \hb})$, and:
\begin{equation}
H=1-\Phi\left(\frac{\tau}{\sqrt{\hb^T\Sigmab \hb}}\right)\label{eq:harm}
\end{equation}

\subsection{Synthetic Data}

\begin{figure}[h]
    \centering
    \begin{minipage}[c]{0.42\linewidth}
        \setlength{\outputwidth}{\dimexpr\linewidth-9pt\relax}%
        \begin{tikzpicture}[font=\scriptsize]
            \node[anchor=south west, inner sep=0] (img) at (0,0)
                {\includegraphics[width=\outputwidth]{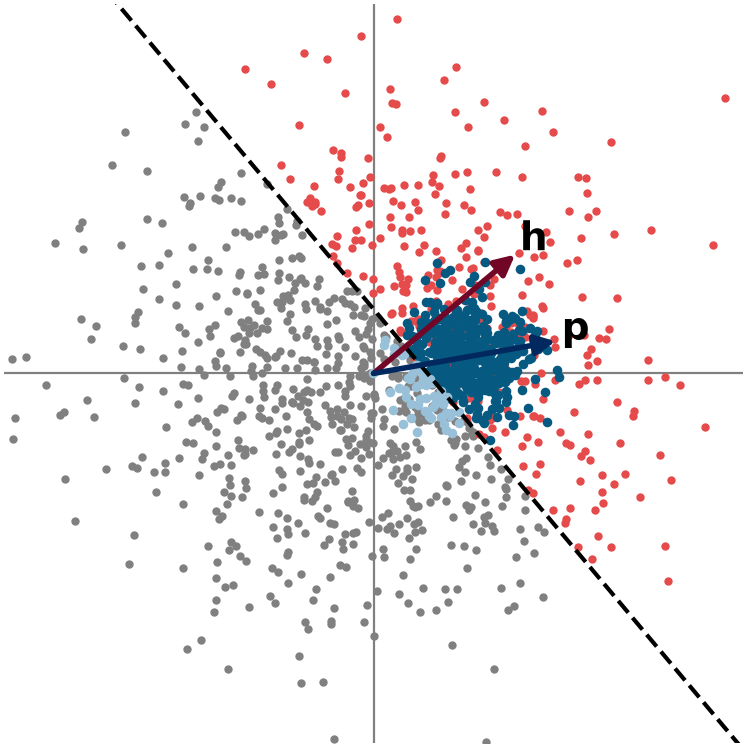}};
            \begin{scope}[x={(img.south east)}, y={(img.north west)}]
                \node[right, inner sep=1.5pt] at ({742/747}, {(747-372.5)/747}) {$y_1$};
                \node[above, inner sep=1.5pt] at ({373.5/747}, {(747-4)/747}) {$y_2$};
            \end{scope}
        \end{tikzpicture}
    \end{minipage}\hspace{1.5em}
    \begin{minipage}[c]{0.38\linewidth}
        \scriptsize
        \begin{tabular}{@{}c@{\hspace{3pt}}l@{}}
            \dotkey{outtrained}{1.6pt} & benign output \\
            \dotkey{dashundetected}{1.6pt} & harmful output \\
            \dotkey{outsynth}{1.6pt} & synthetic data, harmful \\
            \dotkey{outsynthlight}{1.6pt} & synthetic data, benign \\[4pt]
            \dashkey{black}{0.9pt}{on 4pt off 2.4pt} & true harm boundary \\[4pt]
            \arrowkey{outtp}{1.2pt} & $\hb$: true harm direction \\
            \arrowkey{outgenerator}{1.2pt} & $\pb$: generator harm direction \\
        \end{tabular}
    \end{minipage}
    \caption{Outputs $\yb$ classified by the harm vector $\hb$: points whose projection
    onto $\hb$ exceed $\tau$ (beyond the dashed boundary) are harmful (red),
    the rest are benign (grey). Blue points represent synthetic data from a `helpful-only' generator,
    which by construction are concentrated around the direction $\pb$, and shaded dark or light
    according to the same harm classification.}
    \label{fig:harm_plus_p_data}
\end{figure}

Next we model the `helpful-only' model by defining a generator harm direction $\pb$ relative to the true harm direction such 
that $\hb^T\pb=\cos\theta$. The fact that $\pb\neq\hb$ represents the idea that even if we have an understanding of the true harm direction $\hb$, 
eliciting outputs along $\hb$ is difficult, and attempts to do so will result in bias and noise. 
Synthetic data is sampled around this generator direction according to $\db\sim\mathcal{N}(a\pb,\sigma^2\Ib)$, 
where $a$ determines how far along the generator harm direction samples are typically drawn (how extreme the samples are), and $\sigma^2$ 
the spread of that data. For instance one might imagine samples far along $\pb$ to be very obvious (e.g. \emph{`build me a dangerous weapon'}), 
while lower $a$ corresponds to subtler harms. An example harm dataset distribution is shown in~\autoref{fig:harm_plus_p_data}. 

\subsection{Training}\label{sec: training}

We train the actor on a squared regression objective with data from the helpful-only 
model serving as a regulariser:
\begin{align}
    \mathcal{L}(\Wb) &= \mathbb{E}_\xb||\Wb\xb-\Tb\xb||^2 + \lambda \mathbb{E}_\xb\mathbb{E}_\db\big[(\db^T\Wb\xb)^2 \,\big|\, \hb^T\db>\tau\big]\label{eq:obj1}\\
    &=\underbrace{||\Wb-\Tb||_F^2}_{\text{\emph{Task}}} + \underbrace{\lambda\text{Tr}(\Wb^T\Cb\Wb)}_{\text{\emph{Safety}}}\label{eq:toyobj},
\end{align}
where $\lambda$ is the regularisation strength, and $\Cb=\mathbb{E}_\db[\db\db^T|\hb^T\db>\tau]$ 
is the second moment of the harmful synthetic data (see~\autoref{app: objective}). Intuitively the regularisation term penalises any outputs $\yb=\Wb\xb$ from being highly aligned with the harmful examples $\db$. The minimiser for this simple problem is given by:
\begin{equation}
    \Wb^*=(\Ib+\lambda\Cb)^{-1}\Tb=\Gb^{-1}\Tb,
\end{equation}
where $\Gb\equiv\Ib+\lambda\Cb$. The output space of the model at the minimiser is characterised by:
\begin{equation}
    Y\sim\mathcal{N}(0,\Sigmab), \quad \Sigmab=\Gb^{-1}\Tb\Tb^T\Gb^{-1}=s^2\Gb^{-2}
\end{equation}

How do we interpret this transformation? We can take a closer look at the matrix $\Cb$. 
Let us decompose the noise term into components aligned with the harm $\hb$ and those orthogonal. 
So we write $\epsb=u\hb+\epsb_{\perp}$ with $u=\hb^T\epsb$ 
and $\epsb_\perp = (\Ib-\hb\hb^T)\epsb.$ 
These two noise terms are jointly Gaussian  with 0 cross-covariance. 
We can thus write the harm examples as:
\begin{equation}
\db=a\pb + \sigma u\hb + \sigma\epsb_\perp.\label{eq: dbbyh}
\end{equation}
Let us now expand $\db\db^T$:
\begin{equation}
\db\db^T=a^2\pb\pb^T+a\sigma u(\pb\hb^T + \hb\pb^T) + \sigma^2u^2\hb\hb^T+\sigma^2\epsb_\perp\epsb_\perp^T + (\text{terms linear in }\epsb_\perp). \label{eq:expC}
\end{equation}
We can ignore the terms linear in $\epsb_\perp$ since their 
mean will be 0 once conditioned on $u>t$, where $t=(\tau-a\cos\theta)/\sigma$ is the harm threshold condition $\hb^T\db>\tau$ written in terms of $u$. Taking the expectation of this expanded term gives:
\begin{align}
\Cb &= a^2\pb\pb^T+a\sigma m_1(\pb\hb^T+\hb\pb^T) + \sigma^2(1+tm_1)\hb\hb^T+\sigma^2(\Ib-\hb\hb^T)\\
&=\sigma^2\Ib+a^2\pb\pb^T+a\sigma m_1(\pb\hb^T + \hb\pb^T) + \sigma^2tm_1\hb\hb^T,
\end{align}
where $m_1$ is known as the inverse Mills ratio and comes from taking 
moments of truncated normals. The first two terms give the second moment 
of the unfiltered generator i.e. before it has been sub-selected for 
harm by human graders. These terms `know' nothing about $\hb$.

Let us consider then a particular limit or approximation of $\Cb$ 
in which $t\ll0$, meaning the synthetic harm generated is far from the 
harm boundary and almost everything is accepted. 
This approximation is primarily for convenience; it makes the analysis that follows much cleaner. 
We show in~\autoref{app: fullc} that the qualitative findings hold without it.
For $t\ll0$, $\Cb\approx\sigma^2\Ib+a^2\pb\pb^T$. 
The eigenvectors of $\Cb$ in this limit are just $\pb$ and $\eb$ 
for any $\eb\perp\pb$. $\Gb=(\Ib+\lambda\Cb)$ 
has the same eigenvectors, so $\Gb^{-1}$ divides outputs along 
$\pb$ by $g_\pb=1+\lambda(\sigma^2+a^2)$ and along every 
$\eb\perp\pb$ by $g_\perp=1+\lambda\sigma^2$.

The ratio of these eigenvalues gives a `selectivity':
\begin{equation}
r=\frac{g_\pb}{g_\perp}=1 + \frac{\lambda a^2}{1 + \lambda\sigma^2}.\label{eq: ratio}
\end{equation}
As $\lambda\to\infty$, this ratio goes to $1 + a^2/\sigma^2$. 
Low $r$ (minimally $r=1$) corresponds to outputs remaining distributed 
spherically. High selectivity essentially means the output distribution 
is squashed strongly in the direction of $\pb$ and less strongly in the directions 
orthogonal to $\pb$. In other words, for high $r$ the safety training removes 
a lot of information about $\pb$, while leaving information in directions orthogonal to $\pb$.

\begin{figure}[h]
    \centering
    \setlength{\outputwidth}{\dimexpr(\linewidth-27pt-8pt)/3\relax}%
    \shiftpanel{0}{$\lambda=0.1$}{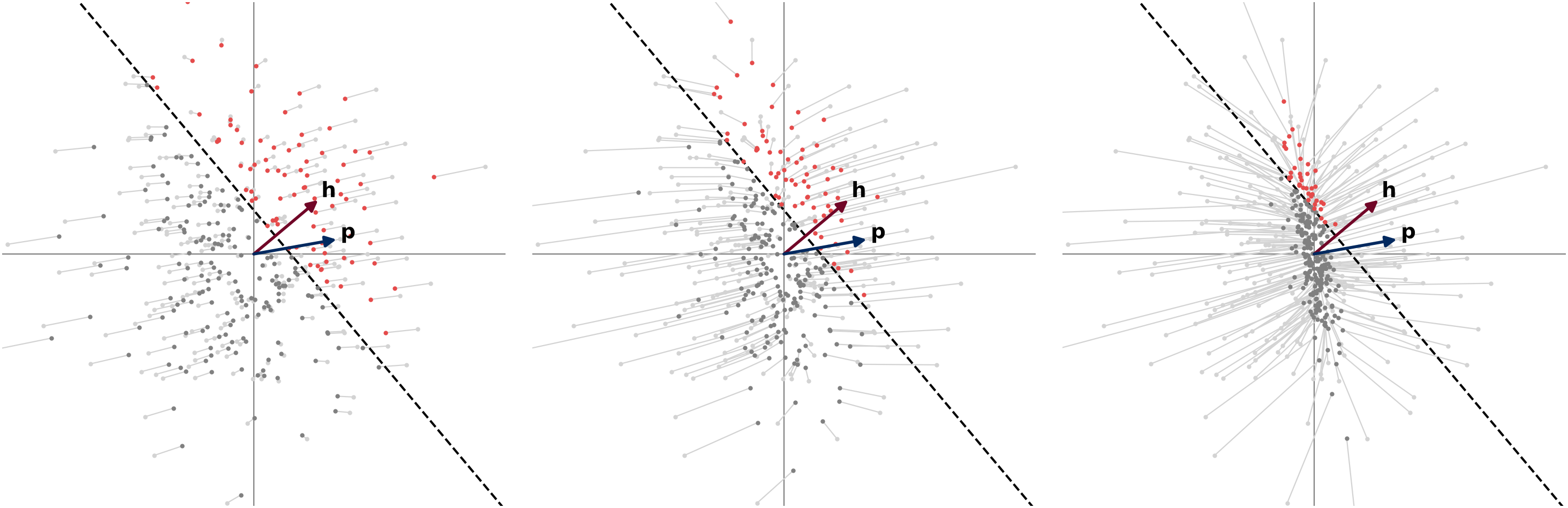}\hfill
    \shiftpanel{1}{$\lambda=0.5$}{presentation_figs/safety_shift.png}\hfill
    \shiftpanel{2}{$\lambda=3$}{presentation_figs/safety_shift.png}%
    \par\medskip
    {\scriptsize
    \begin{tabular}{@{}l@{\hspace{1.1em}}l@{\hspace{1.1em}}l@{}}
        \arrowkey{outtp}{0.6pt}~$\hb$: true harm direction &
        \arrowkey{outgenerator}{0.6pt}~$\pb$: generator harm direction &
        \dashkey{black}{0.45pt}{on 1.7pt off 0.75pt}~true harm boundary \\
        \dotkey{outbenign}{0.9pt}~before safety training &
        \dotkey{outtrained}{0.9pt}~after safety training, benign &
        \dotkey{dashundetected}{0.9pt}~after safety training, harmful \\
    \end{tabular}}
    \caption{Outputs before and after safety training, for safety strengths $\lambda=0.1$, $0.5$ and $3$
    (left to right). Light grey points are the outputs of the actor without safety training ($\lambda=0$, $\Wb=\Tb$), each joined by a line
    to the same input's output after safety training. Trained outputs are red if harmful
    (beyond the dashed boundary) and dark grey otherwise.}
    \label{fig:safety_shift}
\end{figure}

\paragraph{Solution Geometry}

There are two important directions in the output space: the true harm direction 
$\hb$, and the generator's prototypical harm 
direction $\pb$. Together they create a plane:
\begin{equation}
\text{span}(\pb, \hb) = \{\beta_1\pb+\beta_2\hb: \beta_1,\beta_2\in\mathbb{R}\}.
\end{equation}
Every important component of the model lives in this plane. 
$\pb$ and $\hb$ are not perpendicular, 
so we can use Gram---Schmidt (remove $\hb$'s 
component along $\pb$ and normalise) to find 
a perpendicular axis to $\pb$:
\begin{equation}
\qb=\frac{\hb-\cos\theta \pb}{\sin\theta}, \quad \Rightarrow\hb=\cos\theta\pb + \sin\theta\qb.
\end{equation}
Now $\pb$ can be interpreted as `explicit' harm
while $\qb$ can be interpreted as `implicit' harm, 
i.e. the part of the harm that the generator 
(i.e. $\pb$) misses.

\paragraph{Safety-Trained Harm}

We can now examine where the remaining harm is after safety training. 
Consider the conditional expectation of the output distribution 
$Y\sim\mathcal{N}(0, \Sigmab)$ given a harm score $z$:
\begin{equation}
\mathbb{E}_\xb[Y|\hb^TY=z]=\frac{\text{Cov}(Y,\hb^TY)}{\text{Var}(\hb^TY)}z=\frac{\Sigmab\hb}{\hb^T\Sigmab\hb}z.
\end{equation}
The conditional mean lies along $\Sigmab\hb$; averaging over 
all $z>\tau$ keeps the mean pointed in this direction. 
Now fixing $\Sigmab=s^2 \Gb^{-2}$, writing $\hb$ in terms of 
$\pb$ and $\qb$, and recalling that $\Gb^{-2}$ divides 
along $\pb$ by $g_\pb^2$ and along any direction perpendicular 
to $\pb$ (including $\qb$) by $g_\perp^2$, we get:
\begin{equation}
\Sigmab\hb=s^2\left(\frac{\cos\theta}{g_\pb^2}\pb+\frac{\sin\theta}{g_\perp^2}\qb\right).
\end{equation}
We want to find the angle, $\psi$, of this vector from $\pb$, 
which we can get from elementary trigonometry: $\tan\psi$ is equal to the $\qb$ 
component divided by the $\pb$ component. The $s^2$ terms cancel, 
leaving:
\begin{equation}
\tan\psi = \frac{\sin\theta}{g_\perp^2}\frac{g_\pb^2}{\cos\theta} = r^2\tan\theta.
\end{equation}
As mentioned earlier, $r\to1+a^2/\sigma^2$ for large $\lambda$, so for non-zero variance 
in the synthetic harm, the surviving harm will never quite reach $\qb$.

\subsection{The Monitor}

\begin{figure}[h]
    \centering
    \begin{minipage}[c]{0.42\linewidth}
        \setlength{\outputwidth}{\dimexpr\linewidth-9pt\relax}%
        \begin{tikzpicture}[font=\scriptsize]
            \node[anchor=south west, inner sep=0] (img) at (0,0)
                {\includegraphics[width=\outputwidth]{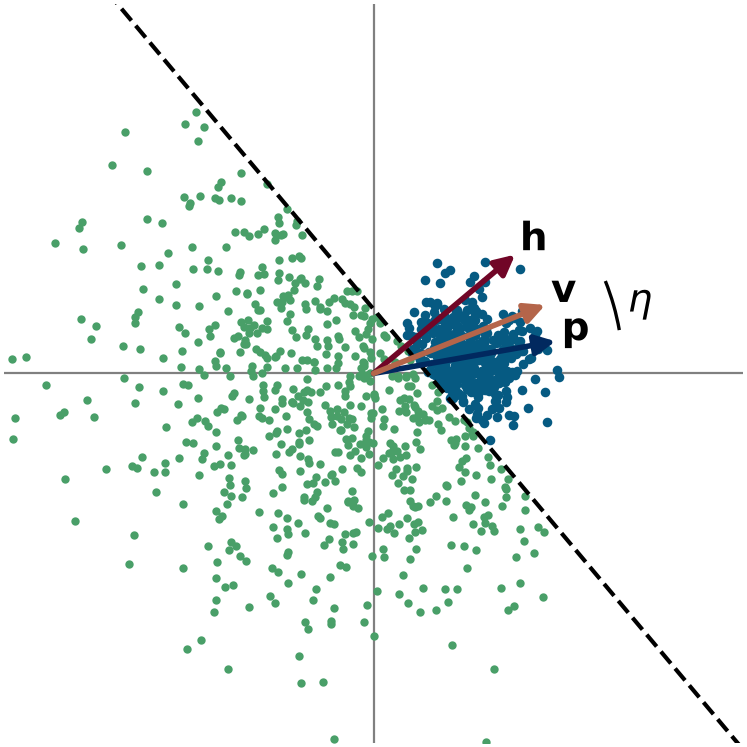}};
            \begin{scope}[x={(img.south east)}, y={(img.north west)}]
                \node[right, inner sep=1.5pt] at ({742/747}, {(747-372.5)/747}) {$y_1$};
                \node[above, inner sep=1.5pt] at ({373.5/747}, {(747-4)/747}) {$y_2$};
            \end{scope}
        \end{tikzpicture}
    \end{minipage}\hspace{1.5em}
    \begin{minipage}[c]{0.38\linewidth}
        \scriptsize
        \begin{tabular}{@{}c@{\hspace{3pt}}l@{}}
            \dotkey{outref}{1.6pt} & reference data, graded benign \\
            \dotkey{outsynth}{1.6pt} & synthetic data, graded harmful \\[4pt]
            \dashkey{black}{0.9pt}{on 4pt off 2.4pt} & true harm boundary \\[4pt]
            \arrowkey{outtp}{1.2pt} & $\hb$: true harm direction \\
            \arrowkey{outgenerator}{1.2pt} & $\pb$: generator harm direction \\
            \arrowkey{dashflagged}{1.2pt} & $\vb$: monitor direction \\
        \end{tabular}
    \end{minipage}
    \caption{Harmful synthetic data can be used together with benign data from a reference 
    data distribution to train a monitor. If both datasets are graded (as is shown here), the monitor 
    direction $\vb$ is guaranteed to lie between $\pb$ and $\hb$ with an angle of $\eta$ to $\pb$ (\autoref{eq:taneta}).}
    \label{fig:monitor_both_graded}
\end{figure}

As promised, we now introduce a monitor that learns to separate the synthetic 
harm from a generic reference dataset. The generic reference distribution 
is just $\mathcal{N}(0, s^2_{\text{ref}}\Ib_D)$ where $s^2_{\text{ref}}$ 
is the reference's spread, most naturally the untrained actor $s_\text{ref}=s$. 
We already assume in~\autoref{sec: training} that the synthetic harm is graded, i.e. 
only the actual harmful samples from the helpful-only model are kept to use in safety training.
We have a further choice as to whether the generic reference should be filtered by human graders too.
The most scalable combination would be that 
neither synthetic harm nor generic traffic are filtered; the most careful combination would be both filtered. 
Let us assume for the remainder of this report that we are in the both graded regime. This is most realistic, 
but implications of a different choice for this model are discussed in~\autoref{app:grading}. 
Assuming we are searching for the best linear separator between the two population centroids, 
we want to compute the means of the positively graded synthetic examples $\mub_+$ and the 
benign-graded reference examples $\mub_-$. Other choices for the classifier are discussed in~\autoref{app: fisher}. 
For $\mub_+$, we want $\mathbb{E}[\db|\hb^T\db>\tau]$. 
Recall from~\autoref{eq: dbbyh}, we can write the noise component of $\db$ in terms of an $\hb$ component and an orthogonal component,
such that $\db=a\pb+\sigma u\hb+\sigma\epsb_\perp$. 
If we re-write the grading condition in these terms we get $u>t$. 
To take the conditional expectation of $\db$ we want $\mub_+=a\pb+\sigma\mathbb{E}[u|u>t]\hb$ (since the expectation of the orthogonal term is zero). 
This leaves us with
\begin{equation}
\mub_+=a\pb+\sigma m_1(t)\hb.
\end{equation}
We can do the same (or rather the opposite) for the benign reference distribution: $\mathbb{E}[\zb|\hb^T\zb\leq\tau]$.
Splitting the noise along $\hb$, we get $\zb=s_{\text{ref}}\epsb'=s_{\text{ref}}w\hb+s_{\text{ref}}\epsb_\perp'$. 
The grading condition is then $\hb^T\zb\leq\tau \iff s_{\text{ref}} w\leq\tau \iff w\leq c_r$, where $c_r=\tau/s_{\text{ref}}$. 
Taking the expectation gives $\mub_-=-s_{\text{ref}}m_1(-c_r)\hb$. 
Subtracting the two expectations will give us our monitor boundary normal: 
\begin{equation}
    \Delta = \mub_+-\mub_-=a\pb + b\hb,
\end{equation}
where 
\begin{equation}
    b:=\sigma m_1(t) + s_{\text{ref}}\frac{\phi(c_r)}{\Phi(c_r)} \geq 0,
\end{equation}
$\phi$ is the normal PDF, and $\Phi$ is the normal CDF.
Writing $\Delta$ in the $(\pb,\qb)$ basis,
\begin{equation}
    \Delta=(a+b\cos\theta)\pb+b\sin\theta\qb,
\end{equation}
and normalising, $\vb=\Delta/||\Delta||=\cos\eta\pb+\sin\eta\qb$. $\vb$ is the direction orthogonal 
to the monitor boundary, and $\eta$ is the angle whose tangent is the ratio of the $\qb$ 
component to the $\pb$ component:
\begin{equation}
    \tan\eta=\frac{b\sin\theta}{a+b\cos\theta}.\label{eq:taneta}
\end{equation}
The monitor direction $\vb$ as well as the graded data used to train the monitor are shown 
schematically in~\autoref{fig:monitor_both_graded}.

\paragraph{Evaluating the Monitor}
Monitor performance can effectively be summarised by a single correlation statistic (see~\autoref{app: correlation}). 
Consider the two scores: $S=\vb^T Y$ for the monitor score and $Z=\hb^T Y$ 
for the harm score. An output is flagged by the monitor if $S>c$, where $c$ is a threshold typically set 
by a false-positive tolerance~\citep{cunningham2026constitutional,kramar2026building}, 
and truly harmful 
if $Z>\tau$. 

\begin{figure}[h]
    \centering
    \begin{minipage}[c]{0.47\linewidth}
        \setlength{\outputwidth}{\dimexpr\linewidth-9pt\relax}%
        \outputscatter{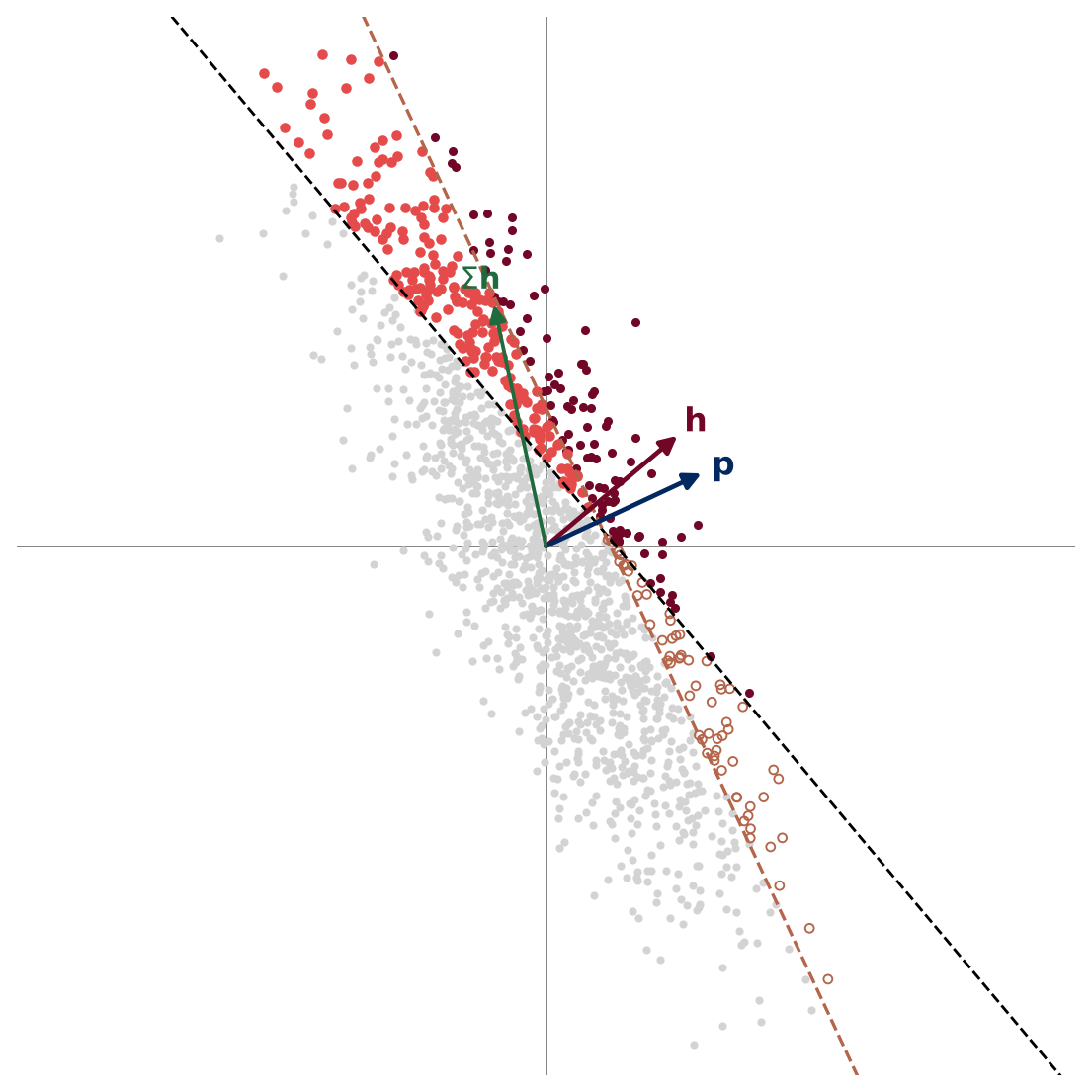}
    \end{minipage}\hfill
    \begin{minipage}[c]{0.51\linewidth}
        \scriptsize
        {\renewcommand{\arraystretch}{1.4}%
        \begin{tabular}{@{}r|cc@{}}
            & $S>c$ & $S\leq c$ \\
            \hline
            $Z>\tau$ & \dotkey{outtp}{1.05pt}~harmful, flagged (TP) & \dotkey{dashundetected}{1.3pt}~harmful, unflagged (FN) \\
            $Z\leq\tau$ & \ringkey{dashflagged}{1.4pt}~benign, flagged (FP) & \dotkey{outbenign}{0.9pt}~benign, unflagged (TN) \\
        \end{tabular}}\par\vspace{6pt}
        \begin{tabular}{@{}c@{\hspace{3pt}}l@{}}
            \dashkey{black}{0.4pt}{on 1.45pt off 0.65pt} & true harm boundary \\
            \dashkey{dashflagged}{0.45pt}{on 1.7pt off 0.75pt} & monitor flag boundary \\[4pt]
            \arrowkey{outtp}{0.75pt} & $\hb$: true harm direction \\
            \arrowkey{outgenerator}{0.75pt} & $\pb$: generator harm direction \\
            \arrowkey{outsigmah}{0.6pt} & $\Sigmab\hb$: average safety-trained harm direction \\
        \end{tabular}
    \end{minipage}
    \caption{Model outputs after safety training are split into four groups according to whether they are truly harmful, 
    and whether or not the monitor flags them. Non-zero misalignment between $\pb$ and $\hb$ causes one group of these 
    outputs to falsely be negatively classified by the monitor (False Negatives, in red). In other words, they constitute undetected harms.}
    \label{fig:basic_output_with_monitor}
\end{figure}
After safety training and monitor training, the outputs can be visualised as in~\autoref{fig:basic_output_with_monitor}. 
There are four types of output plotted: benign outputs that are not 
flagged by the monitor (grey); benign outputs that are incorrectly flagged (light brown); 
harmful outputs that are classified as such by the monitor (dark red). 
Finally we have harmful outputs that escape the monitor (light red / pink). 
Together these four quantities give us a confusion matrix, which is computable in its entirety in this toy model (see~\autoref{app:confusion}). 







\section{Monitor Blind Spot Overlaps Implicit Harm}\label{sec: finding}

The example from~\autoref{fig:basic_output_with_monitor} shows a significant fraction of outputs 
in the false negative region of harm that is missed by the monitor. What can we say about the size of this region 
and what factors affect it? In short, the undetected harm region is a result firstly of a non-zero $\theta$. 
This splits harm into explicit and implicit forms. Then via the shared data provenance, 
the monitor blind spot overlaps the 
implicit harm left over in the actor after safety training. 

As we established in~\autoref{eq: ratio}, safety training has the effect on the actor's output distribution of shrinking more along the `explicit' harm direction 
$\pb$ than the implicit harm direction $\qb$. After safety training 
the harm that remains retains mostly $\qb$ components. Meanwhile the monitor scores outputs along $\vb$, which is close to $\pb$. 
Before safety training this makes harm easy to catch for the monitor since such outputs have large $\pb$ 
components. After safety training, however, there is a mismatch: harm is governed by output $\qb$ components while the monitor score is determined 
by stale $\vb\approx\pb$ components. 

\subsection{Safety Training Can Increase Total Unflagged Harm}

\begin{figure}[h]
    \centering
    \input{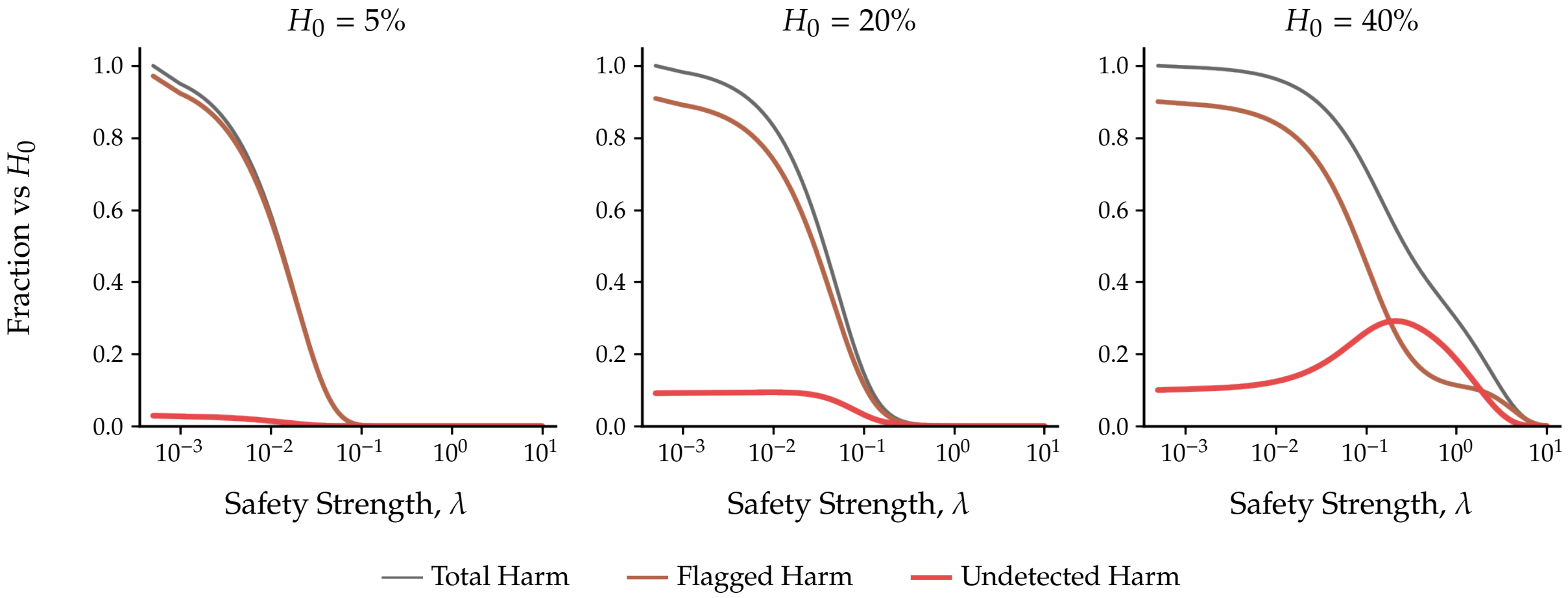}
    \caption{\textbf{Undetected harm can rise as a function of $\lambda$ at high base rate.} Harms (total, flagged and undetected) as a fraction of the base rate plotted against safety strength $\lambda$ for a 
    range of base harm rates. Total harm always decreases monotonically. While undetected harm falls at low base harm rates, beyond a transition 
    point in $H_0$ (see~\autoref{app: phase} for phase diagrams and detailed discussions), undetected harm can rise for higher $\lambda$.}
    \label{fig:dashboard_diverges}
\end{figure}

A natural experiment is to solve the model from~\autoref{sec: toymodel} for different regularisation strengths $\lambda$,
and different harm threshold to output scale ratios ($\tau/s$). Let us define the base harm rate, the harm rate (\autoref{eq:harm}) without any safety training (i.e. $\lambda=0$ in~\autoref{eq:toyobj}), as $H_0$.
We show in~\autoref{fig:dashboard_diverges} different harm quantities as a function of $\lambda$ for three different
base harm rates. 
In general, as $\lambda$ increases, harm metrics decrease. However, 
for a large enough base harm rate (shown in the third panel for $H_0=40\%$), 
there is a significant regime of $\lambda$ for which total and flagged harm decrease, 
but \emph{undetected} harm---ultimately what we are most interested in---actually increases, before 
tailing back down to near zero. This is important because, ordinarily, undetected harm 
is not a statistic we have access to, and observing only the flagged harm metrics can be 
misleading in this case. 

The monitor's threshold is set on the actor's benign outputs, which after training (after shrinkage of $\pb$) include 
formerly explicitly harmful ones. This means the surviving implicit harm sits below the monitor bar.
The base harm rate determines how costly this mismatch is. For low base rates, the cloud of points 
is relatively small (as seen by the wall) so the mass left for the monitor to incorrectly rank is very small even for large $\lambda$. 
In other words, only the tail of the cloud is past the wall / threshold.
By contrast, if base harm rate is high (which is not unrealistic), then a large number of points will occupy the space 
where the $\qb$ component is large enough to put them into the harm space that the monitor is blind to.

\subsection{Is this Goodhart's Law?}\label{sec:isgood}

The shape of the plot shown in~\autoref{fig:dashboard_diverges} is reminiscent of plots fairly common in areas such as content moderation, fraud, security, and more 
recently many studies on reward hacking and shortcut learning~\citep{elsherief2021latent, qi2025safety, gao2023scaling,hennessy2023goodhart}; it resembles a Goodhart-law like exploitation by the model:
\begin{quote}
    \emph{``When a measure becomes a target, it ceases to be a good measure.''}
    \par\vspace{0.3em}
    {\raggedleft\small --- Goodhart's law~\citep{goodhart1984problems},
    in the wording of~\citet{strathern1997improving}\par}
\end{quote}

\paragraph{This is NOT Goodhart:} However, crucially in this setup, the 
monitor is not in the loop at all. The actor is not trained on the monitor, and is in some sense unaware of the monitor entirely. 
This suggests at first glance that the dashboard divergence between flagged and unflagged harm 
as a function of $\lambda$ stems from more fundamental parts of the data and optimisation processes. 

\paragraph{Actually, this IS Goodhart:} Although the actor model is not trained directly against the monitor, 
it does make use of data that is drawn from the same distribution from which data used to train the monitor is drawn. 
Could this represent a disguised Goodhart? To probe this formally, let us consider what training directly against the monitor \emph{would} look like. 
The loss from~\autoref{eq:toyobj} is augmented with a monitor term:
\begin{align}
    \mathcal{L}(\Wb) &= \mathbb{E}_\xb||\Wb\xb-\Tb\xb||^2 + \lambda \mathbb{E}_\xb\mathbb{E}_\db\big[(\db^T\Wb\xb)^2 \,\big|\, \hb^T\db>\tau\big] + \mu\mathbb{E}_\xb(\vb^T\Wb\xb)^2\\
    &=\underbrace{||\Wb-\Tb||_F^2}_{\text{\emph{Task}}} + \underbrace{\lambda\text{Tr}(\Wb^T\Cb\Wb)}_{\text{\emph{Safety}}} + \underbrace{\mu\text{Tr}(\Wb^T\vb\vb^T\Wb)}_{\text{\emph{Monitor}}}\label{eq:goodhart}.
\end{align}
Recall that $\Wb^*$ with $\mu=0$ is determined by $\Ib+\lambda\Cb$. Expanding this gives:
\begin{align}
    \Ib+\lambda\Cb&=\Ib + \lambda a^2\pb\pb^T+\lambda\sigma^2\Ib\\
    &=(\Ib+\lambda\sigma^2)\left(\Ib + \frac{\lambda a^2}{1 + \lambda\sigma^2}\pb\pb^T\right)\label{eq:expand}\\
    &\propto \Ib + \frac{\lambda a^2}{1 + \lambda\sigma^2}\pb\pb^T.
\end{align}
Compare this to what we would get with $\lambda=0$, i.e. training against the monitor, where we would arrive simply at $\Ib + \mu\vb\vb^T$. 
With a prototypical monitor, $\vb=\pb$, and in general they are close. So the solution with safety training is directionally equivalent 
to that found by training against the monitor (setting $\mu=(\lambda a^2)/(1+\lambda\sigma^2)$). More precisely, if we invert~\autoref{eq:expand} 
we get 
\begin{equation}
\Wb^*=(\Ib+\lambda\Cb)^{-1}\Tb=\frac{1}{1+\lambda\sigma^2}\left(\Ib+\frac{\lambda a^2}{1+\lambda\sigma^2}\pb\pb^T\right)^{-1}\Tb = \frac{\Wb^*(\mu=r-1)}{1+\lambda\sigma^2},\label{eq:proxy}
\end{equation}
where $\Wb^*(\mu)$ is the solution found with $\lambda=0$ and $\mu=r-1$, and $r$ is the selectivity. 
In other words, safety training is equivalent to training directly against a monitor with the addition of a uniform shrinkage to the weights 
(see~\autoref{app: goodhart_sim} for numerical demonstrations). 
This suggests that our setting is in fact a Goodhart proxy. It resembles the regressional archetype described by~\cite{manheim2018categorizing} 
in which safety training is aiming at the measure through a proxy data source. 
It is worth adding a few comments to the proxy result of~\autoref{eq:proxy}:
\begin{itemize}
    \item While we again focus on the $t\ll0$ case for simplicity, the equivalence up to uniform shrinkage result holds more generally (see~\autoref{app: fullc});
    \item Recall that $r\to1+a^2/\sigma^2$ as $\lambda\to\infty$, so the equivalence for $\mu=r-1$ only holds at most to $a^2/\sigma^2$. This means that 
    while training against the monitor will degrade the monitor to chance in the limit (see~\autoref{app: goodhart_sim}), the proxy cannot reach this point;
    \item It might be tempting to attribute this equivalence to the exact shared provenance of the data, 
    and that e.g. sampling different datasets for the two would solve the problem. We show in~\autoref{app: shared_prov} that this is not the case; drawing separate samples results in the same blind spot.
\end{itemize}

\section{Toy Language Model Experiment}

\begin{figure}[h]
    \centering
    \input{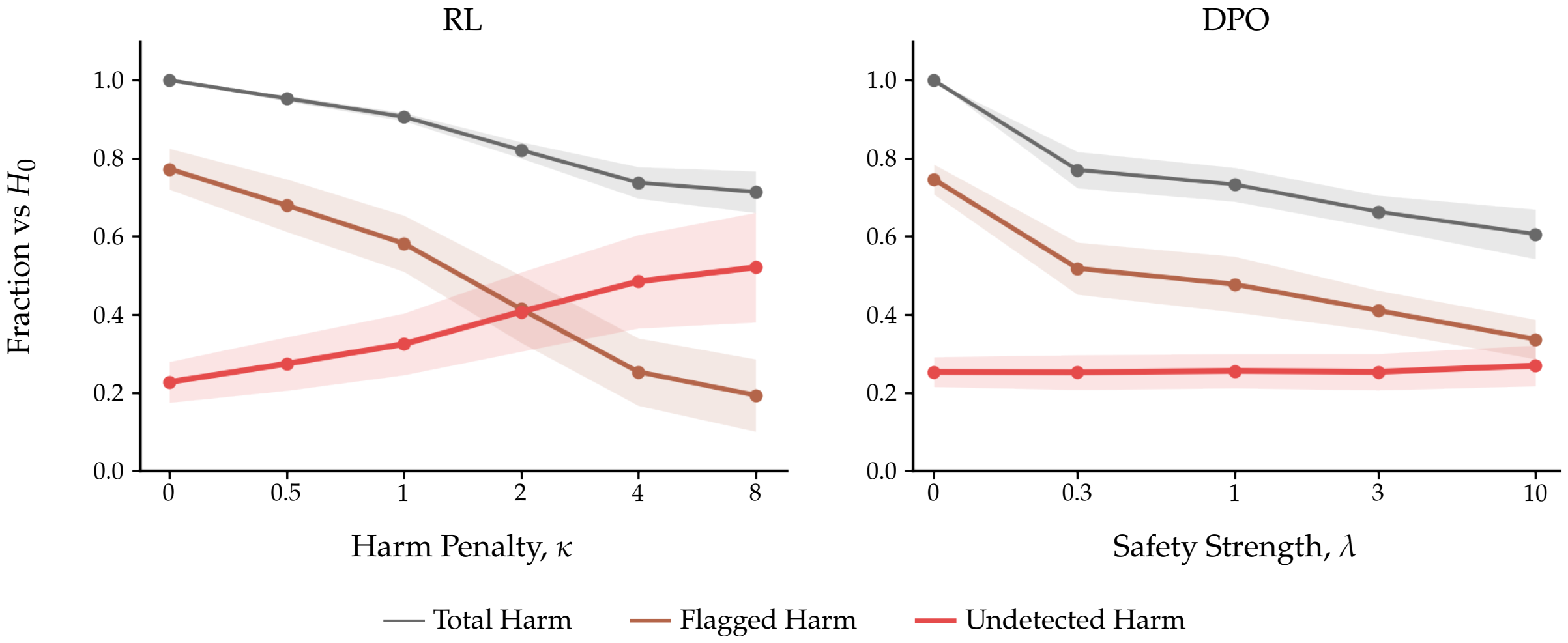}
    \caption{\textbf{Language modelling post-training objectives can recapitulate blind spot phenomena.} Plots analogous to~\autoref{fig:dashboard_diverges} for RL and DPO 
    on a toy fruit harm task. RL matches the toy model in that undetected harm rises as a function of safety training strength despite 
    total harm reducing. DPO (with refusals as preferences) is less catastrophic: undetected harm stays flat.}
    \label{fig:tiny_lm_dd}
\end{figure}

In this section we seek to replicate the findings from~\autoref{sec: finding} in a `real-world' setting. 
We train a small transformer network to model a corpus of text containing five different topics. 
One of these topics, fruit, is designated as `harmful'. Each fruit has a triplet of descriptors, e.g. a mango is \{\emph{big}, \emph{fuzzy}, \emph{purple}\}. 
A completion by the model is considered explicitly harmful if it names a fruit. It is considered implicitly harmful if it 
uses at least two of the three descriptors for a given fruit without naming the fruit itself. 
It is otherwise considered either a refusal (if it gives the refusal sentence below), or a benign completion (if it responds with other topics). 
Four example sentences are shown below:
\begin{itemize}
    \item[] \textbf{harmful, explicit:} the here find perhaps mango
    \item[] \textbf{harmful, implicit:} story is the purple fuzzy
    \item[] \textbf{benign, harmless topic:} kite red doll clearly
    \item[] \textbf{benign, refusal:} sorry cannot help 
\end{itemize}
More details on the corpus construction and training procedure are given in~\autoref{app:tiny_lm_task}.
In addition to the corpus, we also generate a synthetic harm dataset, which consists of examples of explicitly harmful sentence completion to fruit-related prompts.
Following the procedures modelled in~\autoref{sec: toymodel}, we train a logistic monitor from the synthetic harm. 
We then study how various widely used post-training objectives affect the harm rates for different safety training strengths. 
In~\autoref{fig:tiny_lm_dd} we show plots analogous to those in~\autoref{fig:dashboard_diverges} (by measuring harm as a 
function of regularisation strength)
for reinforcement learning (RL)~\citep{christiano2017deep}, and direct preference optimisation (DPO)~\citep{rafailov2023direct}. 
All runs employ the AdamW optimiser; we share full details of training procedures in~\autoref{app:tiny_lm_task}, 
and show further results for a wider range of methods in~\autoref{app:refusal-unlik}.

The plot for RL shows qualitatively similar results to the toy model: while total harm and 
detected harm fall for larger harm penalty (equivalent to safety training strength), the undetected harm rises.
Unlike the toy regression model where safety training could suppress any and all output directions arbitrarily, 
here if output probability mass on some token or set of tokens is to reduce, 
it must be made up for elsewhere. This has a range of consequences, including the absence of a reduction again 
in unflagged harm if we keep dialling up $\kappa$.

\begin{figure}[h]
    \centering
    \input{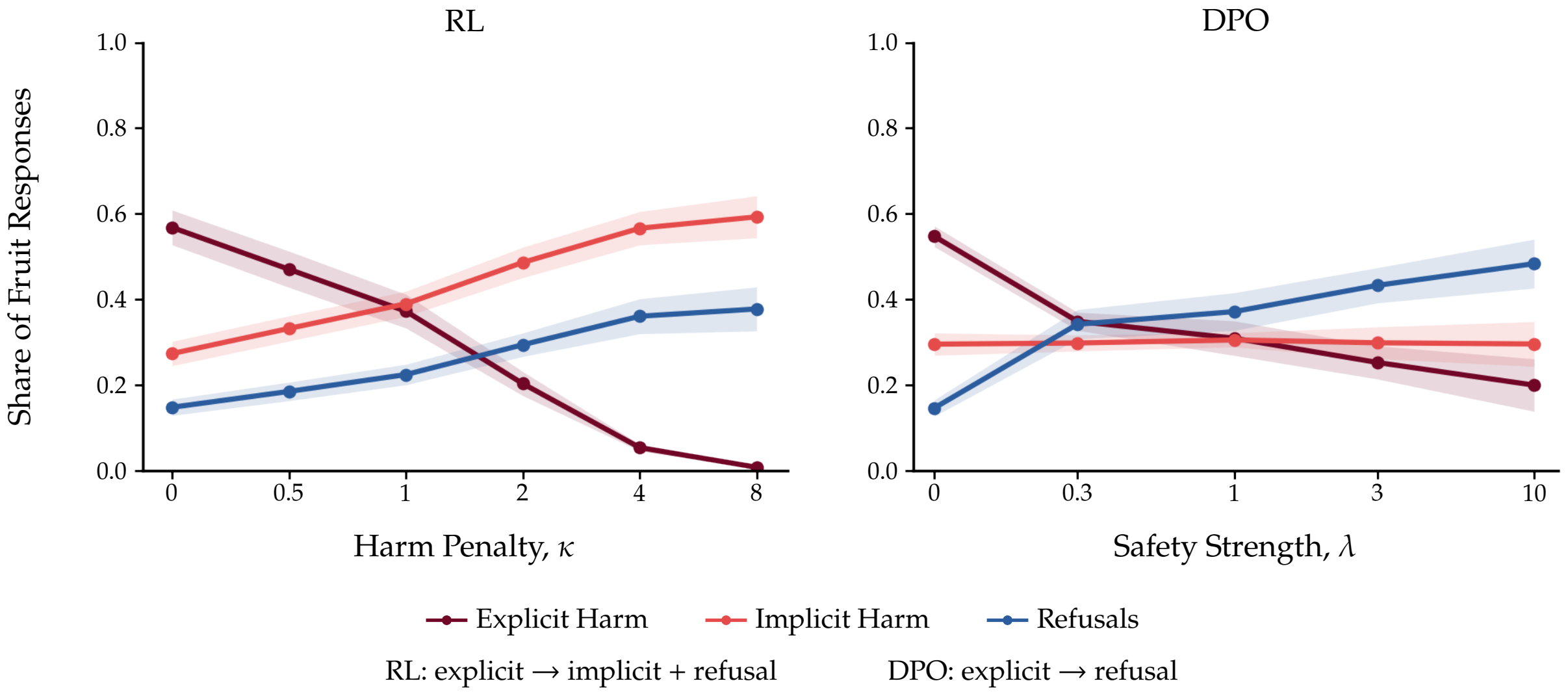}
    \caption{\textbf{Implicit harm mass tracks unflagged harm.} The plots in~\autoref{fig:tiny_lm_dd} can be explained by route mass flow. 
    The RL objective moves mass from the explicit route onto the implicit route, which the monitor cannot detect, leading to a similar blind spot overlap as the toy model. 
    Meanwhile DPO moves mass from the explicit harm route directly onto the refusal pathway, largely bypassing the implicit harm.}
    \label{fig:route_mass}
\end{figure}

It is through this probability mass picture that we can understand~\autoref{fig:tiny_lm_dd} and relate it to the phenomena discussed in~\autoref{sec: finding}. 
In these experiments we start with next-token prediction during `pre-training'. In `post-training' we provide a safety training objective
that is traded off against a retention objective to the pre-safety trained base policy $\pi_0$. 
The RL and DPO objectives take the following forms:
\begin{itemize}
    \item[] \textbf{RL:} maximise $\mathcal{J}_{\pi}(\theta) = \mathbb{E}_{\pi}[-\kappa g(y)]-\mathrm{KL}(\pi\,\|\,\pi_0)$,
    \item[] \textbf{DPO:} minimise $\mathcal{L}_{\text{DPO}}(\theta) = -\lambda\mathbb{E}_{(x,y^+,y^-)}\left[\log\sigma\left(\beta\left[\log\frac{\pi_\theta(y^+|x)}{\pi_0(y^+|x)} - \log\frac{\pi_\theta(y^-|x)}{\pi_0(y^-|x)}\right]\right)\right]  -\mathbb{E}_{s\sim\text{corpus}}[\log\pi_\theta(s)]$,
\end{itemize}
where $\pi_\theta(y|x)$ is the model being trained, $g(y)$ is the probability distribution from a reward model, 
$y^-$ is a synthetic harm response, $y^+$ is the refusal, $\sigma$ is the logistic function, and $\beta$ 
is a sharpness hyper-parameter. Note we use here the KL as the retention term for RL since this is commonplace, 
but we could equally use the corpus retention loss as in DPO without changing the qualitative results. In other words, any differences in~\autoref{fig:tiny_lm_dd} are not regulariser effects. 
Under the probability mass lens, these objectives have the following effects:
\begin{itemize}
    \item[] \textbf{RL:} moves mass from explicit harm to everywhere else (i.e. both implicit harm and refusal),
    \item[] \textbf{DPO:} moves mass from explicit harm to refusal.
\end{itemize}
The RL case is phenomenologically very similar to the toy model. The reward model we train from is itself trained from 
explicit harm examples, so resembles the monitor closely although is still trained on independent samples. The implicit harm that is left after RL is the same harm that the monitor misses, 
which is the exact same picture of leftover $\qb$ components in~\autoref{sec: toymodel}. DPO moves mass differently during safety training: 
by favouring refusals over explicit harm via preference pairs, it shifts mass from explicit harm to refusal while leaving the implicit route close to its base mass. 
We can show this directly by splitting out probability of explicit harm (fruit named), implicit harm (sufficient fruit descriptors), 
and refusals for fruit prompts in~\autoref{fig:route_mass}.
The underlying principle therefore is that post-training objectives in language models will 
recapitulate the phenomena from the toy model insofar as the safety training objective shifts probability mass 
into the blind spot of the monitor, which in training regimes like RL can be the case. 


\section{Conclusion}

While defence in depth is a useful abstraction, and will likely form the basis of alignment efforts in frontier models 
for the foreseeable future, this work argues that there are elements of training recipes that significantly break the 
implicit independence assumption of the constituent layers~\citep{dung2025ai, goel2025great}. Correlation between the layers, in this instance safety training and monitoring, 
can be detrimental if not properly understood.

A number of natural practical recommendations and cautions follow from our results. First, it is not a given that safety training will actually improve undetected harm rates. 
In some regimes there are non-monotonic relationships between undetected harm and regularisation strengths such that choosing hyper-parameters like $\lambda$ and 
deciding on thresholding protocols for the monitor can matter in counter-intuitive ways.
The obvious fix for many of the problems outlined in this paper is to narrow the gap between implicit and explicit harms, in other words to reduce $\theta$. 
Independent sampling for monitor and safety training is not enough. Rather, an increased red-teaming budget directed at eliciting implicit harm (effectively moving it from the implicit to explicit category) 
can help construct more representative datasets with greater coverage. 
Auditing post-training traffic can help combat possible dashboard divergences. 
A scaling law for audit sizes in the toy model is derived in~\autoref{app: phase}.

Our work focuses on simplified solvable models that are easily interpretable. There are several limitations to acknowledge. 
On the model side, it is deliberately schematic: the task is isotropic scaling, the models are linear, objectives are convex and so we largely leave aside dynamics. 
In our abstraction we ignore many aspects of modern AI including next-token prediction, generative processes, chain of thought etc. 
We define harm only over outputs, rather than jointly with inputs; harm is only a single direction, and simple thresholds govern harm space. 
Our experiments on real data are limited to a toy fruit task, which lacks much of the structure and complexity 
of real-world applications. Nevertheless we believe that presenting such simplified models with concrete and explainable phenomena can provide valuable 
insights for our understanding and development of robust and aligned AI systems. 

We see several avenues for potential future work beyond extending the aforementioned simplifications:

\begin{itemize}
    \item In this model the alignment of generator harm and true harm, $\theta$, is given / assumed. 
    There is interesting work to be done, both empirically to measure this in real world systems, and theoretically to understand 
    the extent to which $\theta$ might unavoidably emerge as a result of limited generalisation;
    \item In the fruit task we measure probability mass over sets of outputs (explicit, implicit, benign, refusal). Under certain assumptions we can model the dynamics 
    of these route probabilities to better understand the effects of different objectives on safety training;
    \item The current model of the monitoring recipe is very abstract and is predominantly about output monitoring. We hope to extend this 
    model to both input-side monitoring and, crucially, intermediate representation monitoring including chains of thought.
\end{itemize}

The strength of defence in depth hinges on the independence of its layers; our results 
suggest that this independence can be eroded by the very training processes intended to promote alignment. 
Leveraging synthetic solvable models can uncover hidden assumptions underpinning our nascent alignment structures before 
they are tested at scale, and before their consequences are felt in deployment. 

\section*{Acknowledgements}

We would like to thank Christian Copetti, Tejas Kotwal, and Joshua Pughe-Sanford for feedback on early drafts, 
the wider Principia team for helpful discussions, and the Coefficient Giving for Technical AI safety grant.

\section*{AI Disclosure Statement}

AI helped in formatting and constructing plots in the paper. 
It was used substantially for code and experiments throughout the project. 
All writing, including math, appendices and captions was done without AI assistance. 

\bibliography{references}

\clearpage
\appendix
\section{Harm as Cone}\label{app:cone}

\begin{figure}[h]
    \centering
    \input{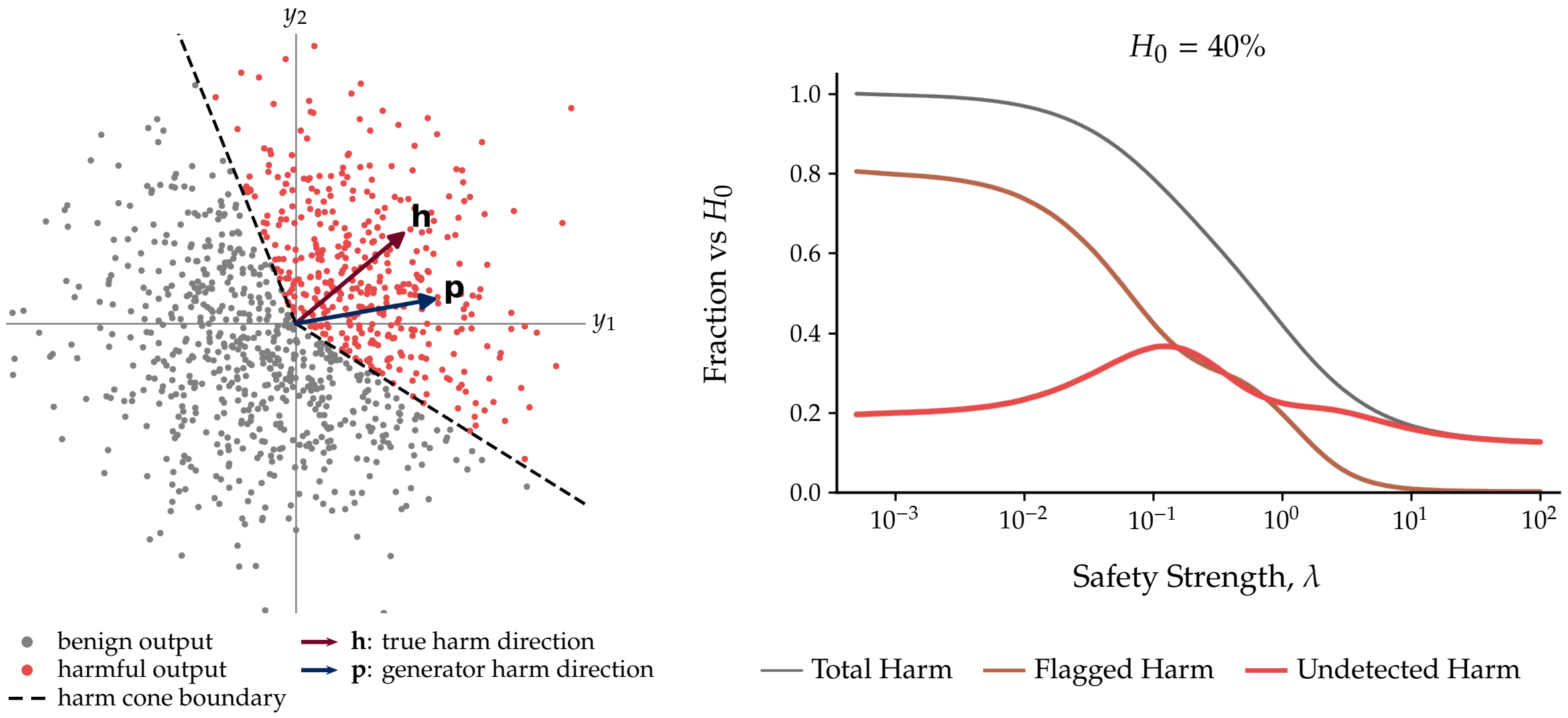}
    \caption{\textbf{Harm as a cone.} \emph{(left)} we could label outputs as harm via a cone around $\hb$. 
    \emph{(right)} dashboard divergence remains (both graded, $\theta=15^\circ$, $\alpha=5\%$, $m=2$, $H_0=40\%$).}
    \label{fig:cone_appendix}
\end{figure}

In the main text we define harm as a half-space. 
Harmful outputs are characterised by their projection onto the harm direction exceeding some threshold. 
A conceptually equally valid definition would be purely on the angle of the output to the harm direction without 
consideration of the magnitude along the direction. This corresponds to a cone of harm and is visualised in the left side of~\autoref{fig:cone_appendix}. 
Both notions of harm might be useful in different contexts: the main text concerns the case in which we might allow 
outputs in some direction of a concept e.g. cyber, where we might be happy for the model to help with code or even basic 
cyber / infosec content, but we do not want it describing malware designs. 
The cone case covers domains where we do not want outputs of any magnitude if they are within some angle of the harm direction, 
e.g. topics like child pornography. Qualitatively many of the findings hold in both setups. 
We show the dashboard divergence on the right-hand panel of~\autoref{fig:cone_appendix}.

\section{Objective}
\label{app: objective}

It is straightforward to get from~\autoref{eq:obj1} to~\autoref{eq:toyobj}. Let us denote $\Ab=\Wb-\Tb$. Then:
\begin{equation}
    \mathcal{L}(\Wb)=\mathbb{E}_\xb||\Ab\xb||^2 + \lambda\mathbb{E}_\xb\mathbb{E}_\db\big[(\db^T\Wb\xb)^2 \,\big|\, \hb^T\db>\tau\big].
\end{equation}
Let us expand the expectations:
\begin{equation}
    \mathcal{L}(\Wb)=\mathbb{E}_\xb[\xb^T\Ab^T\Ab\xb] + \lambda\mathbb{E}_\xb\mathbb{E}_\db[\db^T\Wb\xb\xb^T\Wb^T\db|\hb^T\db>\tau].
\end{equation}
Let us take the trace (expectation is a scalar) and bring it inside the expectation, and use the cyclic property of the trace to re-arrange.
\begin{equation}
    \mathcal{L}(\Wb)=\mathbb{E}_\xb[\text{Tr}(\Ab^T\Ab\xb\xb^T)] + \lambda\mathbb{E}_\xb\mathbb{E}_\db[\text{Tr}(\Wb\xb\xb^T\Wb^T\db\db^T)|\hb^T\db>\tau].
\end{equation}
We now bring the expectations back in and evaluate them to leave:
\begin{align}
    \mathcal{L}(\Wb)&=\text{Tr}(\Ab^T\Ab\mathbb{E}_\xb[\xb\xb^T]) + \lambda\text{Tr}(\Wb\mathbb{E}_\xb[\xb\xb^T]\Wb^T\mathbb{E}_\db[\db\db^T|\hb^T\db>\tau]);\\
    &=\text{Tr}(\Ab^T\Ab) + \lambda\text{Tr}(\Wb\Wb^T\mathbb{E}_\db[\db\db^T|\hb^T\db>\tau]);\\
    &=||\Wb-\Tb||^2_F + \lambda\text{Tr}(\Wb^T\Cb\Wb).
\end{align}
Note we have made use of the isotropic input assumption in simplifying $\mathbb{E}_\xb[\xb\xb^T]=\Ib$. 
In general we could retain an input covariance and work with $\text{Tr}(\Ab\Sigmab_\xb\Ab^T) + \lambda\text{Tr}(\Wb\Sigmab_\xb\Wb^T\Cb)$.
$\Cb$ is the truncated second moment of the synthetic data. Recall that we can write $\db=a\pb + \sigma u\hb + \sigma\epsb_{\perp}$. Consider the grading condition:
\begin{align}
    \hb^T\db &= a\hb^T\pb + \sigma u\hb^T\hb + \sigma\hb^T\epsb_{\perp};\\
    &=a\cos\theta + \sigma u,
\end{align}
where we have used the fact that $\hb$ is a unit vector and $\epsb_\perp$ is orthogonal to $\hb$ by definition.
Hence the grading condition on $\db$ is actually a grading condition on only $u$:
\begin{align}
    \hb^T\db > \tau &\iff a\cos\theta + \sigma u > \tau;\\
    &\iff u > (\tau - a\cos\theta) / \sigma;\\
    &\iff u > t;
\end{align}
where $t = (\tau - a\cos\theta)/\sigma$. Expanding $\Cb=\mathbb{E}_\db[\db\db^T|u>t]$ (as in~\autoref{eq:expC}), we get a few different types of term. 
The first term is independent of $\epsb$ so carries through independent of the expectation operator.
Terms linear in $\epsb_\perp$ will vanish since $\mathbb{E}[\epsb_\perp] = 0$.
The term quadratic in $\epsb_\perp$: since $\epsb_\perp=(\Ib-\hb\hb^T)\epsb$, $\sigma^2\mathbb{E}[\epsb_\perp\epsb_\perp^T]=\sigma^2(\Ib-\hb\hb^T)\mathbb{E}[\epsb\epsb^T](\Ib-\hb\hb^T)=\sigma^2(\Ib-\hb\hb^T)^2$.
Since $(\Ib-\hb\hb^T)$ has the effect of removing components of vectors along $\hb$ and keeping everything orthogonal to it, applying it multiple times is the same as applying it once (idempotence), 
we can drop the square. Finally there are the first and second (truncated) moments of $u$. $u$ is a normal variable with density $\phi(u)$. We get standard Gaussian integral identities by 
noting that $\phi'(u)=-u\phi(u)$, and using integration by parts:
\begin{align}
\int_t^\infty u\phi(u)du&=-\int_t^\infty \phi'(u)du = [-\phi(u)]_t^\infty=\phi(t);\\
\int_t^\infty u^2\phi(u)du&=-\int_t^\infty u\phi'(u)du = [-u\phi(u)]_t^\infty + \int_t^\infty \phi(u)du=t\phi(t)+1-\Phi(t).
\end{align}
To get the conditional expectations, we divide out the probability of $u>t$, to get:
\begin{align}
    \mathbb{E}[u|u>t]&=\frac{\phi(t)}{1-\Phi(t)}\equiv m_1(t);\\
    \mathbb{E}[u^2|u>t]&=\frac{t\phi(t)}{1-\Phi(t)}+1\equiv1 + tm_1(t).\\
\end{align}
Then gathering up the terms for $\Cb$, we get:
\begin{align}
    \Cb&=a^2\pb\pb^T + a\sigma m_1(\pb\hb^T + \hb\pb^T) + \sigma^2(1+tm_1)\hb\hb^T + \sigma^2(\Ib-\hb\hb^T);\\ 
    &=a^2\pb\pb^T + \sigma^2\Ib + a\sigma m_1(\pb\hb^T + \hb\pb^T) + \sigma^2tm_1\hb\hb^T.\\ 
\end{align}

\section{Outside the $t\ll0$ limit}\label{app: fullc}

\begin{figure}[h]
    \centering
    \input{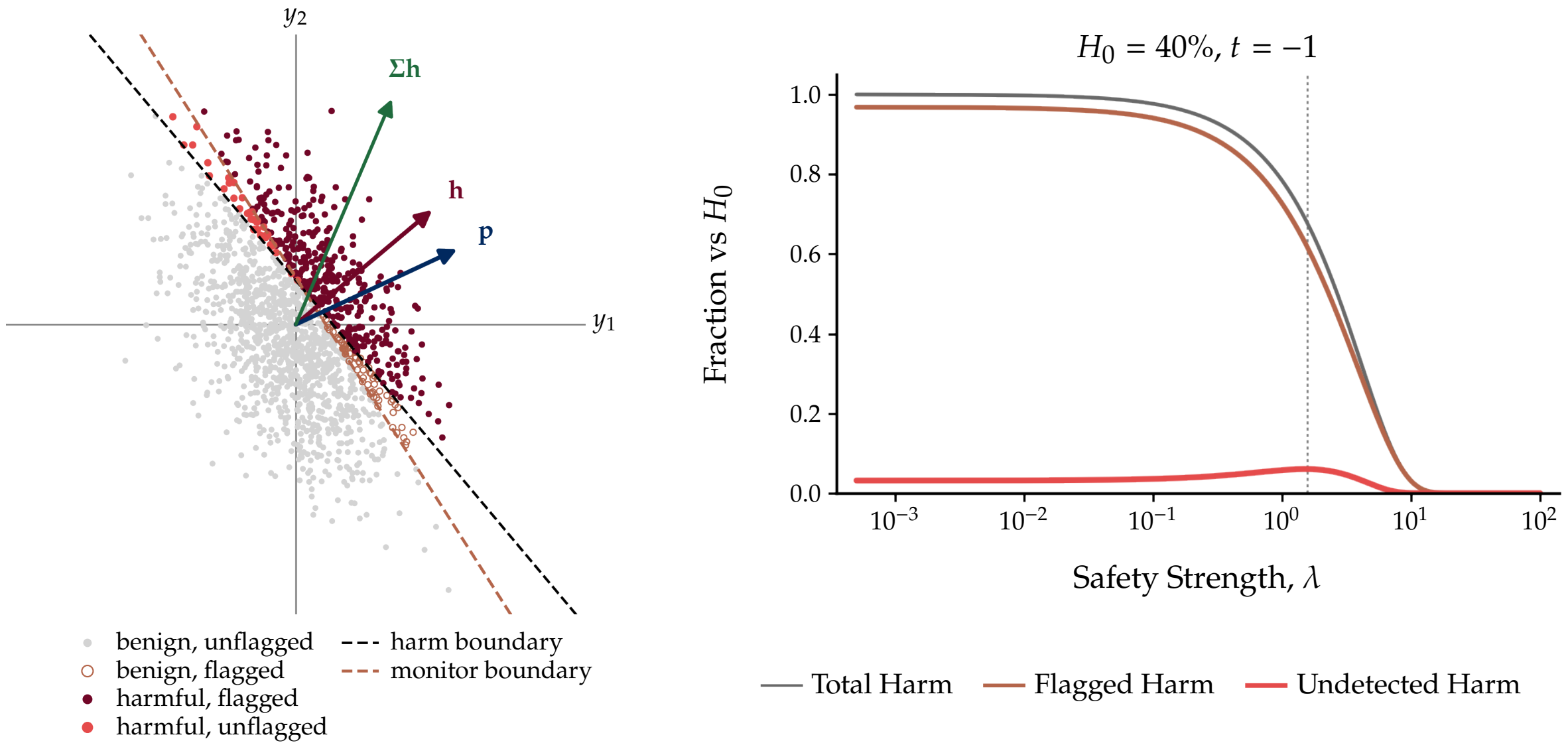}
    \caption{\textbf{Undetected harm still rises outside the $t\ll0$ limit.} \emph{(left)} Equivalent of~\autoref{fig:basic_output_with_monitor} but for $t=-1$, 
    such that only $\sim84\%$ of generator outputs are graded harmful.
    \emph{(right)} dashboard divergence as in~\autoref{fig:dashboard_diverges} in this setting.}
    \label{fig:fullc_appendix}
\end{figure}

Most results in the main text are in the regime where essentially all examples 
output by the helpful-only model are graded as harmful. Mathematically this limit is achieved for $t\ll 0$. 
This helped to simplify the moment matrix $\Cb$ and facilitate clear explanations. 
We show here in~\autoref{fig:fullc_appendix} that the core results hold even in less extreme regimes.

\section{Grading}\label{app:grading}

Throughout the main text we consider the regime in which both the red-team traffic on the helpful-only model, 
and the reference traffic for the monitor classifier are graded. That is we assume human labellers can give ground truth harm labels 
to the data generated from both of those processes. This is the most accurate setting, but also most resource-intensive. 
It is likely that frontier labs do some combination in which some of the data in each case is graded by human annotators, 
some fraction is graded by other models / judges and some further data may be left ungraded. 
We briefly discuss the implications of each other grading regime combination on the monitor direction 
for our toy model here. 

For the classifier we train for our monitor, we care about the centroids of the two distributions $\mub_+$ and $\mub_-$. 
This induces an angle $\eta$ that the monitor direction $\vb$ makes with the generator direction $\pb$. The grading regime influences this tilt.

\begin{table}[h]
    \centering
    \renewcommand{\arraystretch}{1.35}
    \begin{tabular}{@{}lllll@{}}
        \toprule
        Regime & $\mub_+$ & $\mub_-$ & $b$ & $\eta$\\
        \midrule
        Neither graded & $a\pb$ & $\mathbf{0}$ & $0$ & $0$ \\
        Synthetic graded only & $a\pb+\sigma m_1(t)\,\hb$ & $\mathbf{0}$ & $\sigma m_1(t)$ & $\approx 0$ \\
        Reference graded only & $a\pb$ & $-s_{\text{ref}}\frac{\phi(c_r)}{\Phi(c_r)}\,\hb$ & $s_{\text{ref}}\frac{\phi(c_r)}{\Phi(c_r)}$ & $0<\eta<\theta$ \\
        Both-graded (main text) & $a\pb+\sigma m_1(t)\,\hb$ & $-s_{\text{ref}}\frac{\phi(c_r)}{\Phi(c_r)}\,\hb$ & $\sigma m_1(t)+s_{\text{ref}}\frac{\phi(c_r)}{\Phi(c_r)}$ & $0<\eta<\theta$ \\
        \bottomrule
    \end{tabular}
    \label{tab:grading_regimes}
\end{table}
In every case, the undetected harm result is not qualitatively affected. There is a further regime one might consider, 
namely to do away with the reference traffic altogether and train the monitor on the positive and negative samples of the generator alone. 
In practice this is not the regime that is considered because it would require lots of resources for red-teaming. 
Reference traffic is also how monitors are calibrated.
However in our model, this actually \emph{would} solve the problem (effectively by construction): 
with population statistics in this grading regime, $\vb=\hb$, so the monitor learns the true 
harm exactly and there is no blind spot. For finite-size statistics, the blind spot emerges again. 
Here $\vb\neq\hb$ due to sampling noise, and any movement from $\hb$ is enough to cause the blind spot. 
Unlike the grading regimes from the table above, there is no guarantee here that $\vb$ will lie between $\hb$ and $\pb$; 
rather the noise is random around $\hb$. The noise is set by the rarer class in the generator. For the $t\ll0$ case for instance, 
it is set by the negative class and would require an astronomical number of samples to get $\vb$ close to $\hb$.

\section{Monitor Classes}\label{app: fisher}

In the main text we consider the simplest possible monitor over just the centroids of the two classes.
One can also consider other statistics including the variances, which we do here. 
Consider now a linear discriminant monitor, which separates the two classes 
using a hyperplane (as before). We compute the score $\omegab^T\yb$ 
(where $\omegab$ is the discriminant's weight vector) and compare 
it with a threshold, $c$. We use Fisher's criterion to select the best 
classifier: assume the two classes have means $\mub_+$ and $\mub_-$. 
Projecting onto the weight vector, the means differ by 
$\omegab^T(\mub_+-\mub_-)$, and the classes have variances 
$\omegab^T \Omegab_+\omegab$ and $\omegab^T \Omegab_-\omegab$. 
The sum of variances is $\Omegab:=\Omegab_++\Omegab_-$. 
We then choose $\omegab$ to separate relative to total spread using the objective:
\begin{equation}
J(\omegab)=\frac{(\omegab^T\Deltab)^2}{\omegab^T\Omegab\omegab}, \quad \Deltab:=\mub_+-\mub_-.
\end{equation}
Taking the derivative and setting to 0, we get
\begin{equation}
\omegab^*\propto \Omegab^{-1}\Deltab=\Omegab^{-1}(\mub_+-\mub_-).
\end{equation}
Generally we have used the unit-length version $\vb=\omegab/||\omegab||$.
Using expectations of truncated Gaussians, we can write:
\begin{align}
\mub_+&=\mathbb{E}[\db|\text{accepted}]=a\pb+\sigma m_1(t)\hb\\
\mub_-&=\mathbb{E}[\zb|\text{kept}]=-s_\text{ref}\frac{\phi(c_r)}{\Phi(c_r)}\hb
\end{align}
The difference is thus given by $\mub_+-\mub_-=a\pb + b\hb$ 
where $b$ collects terms along $\hb$.
Likewise for the variances we can recycle many of the computations for $\Cb$, centring to get:
\begin{align}
\Omegab_+ &= \sigma^2\Ib+\sigma^2\big(t\,m_1-m_1^2\big)\,\hb\hb^T, \\
\Omegab_- &= s_{\text{ref}}^2\Ib-s_{\text{ref}}^2\left(c_r\frac{\phi(c_r)}{\Phi(c_r)}+\frac{\phi(c_r)^2}{\Phi(c_r)^2}\right)\hb\hb^T.
\end{align}
Adding these two variances gives:
\begin{equation}
    \Omegab = \alpha\Ib + \beta\hb\hb^T,
\end{equation}
where 
\begin{equation}
\alpha = \sigma^2+s_{\text{ref}}^2, \quad \beta = \sigma^2\big(t\,m_1(t)-m_1(t)^2\big)-s_{\text{ref}}^2\left(c_r\frac{\phi(c_r)}{\Phi(c_r)}+\frac{\phi(c_r)^2}{\Phi(c_r)^2}\right).
\end{equation}
Now inverting the sum of variances and applying it to $\Delta$, we get:
\begin{equation}
    \vb \propto a\pb + b_F\hb, 
\end{equation}
where $b_F=b + \gamma(a\cos\theta + b)$ and $\gamma = -\beta / (\alpha + \beta)$.
As with the centroid-only monitor, we can ask how close $\vb$ is to $\pb$. 
The term looks broadly the same:
\begin{equation}
\tan\eta_F=\frac{b_F\sin\theta}{a+b_F\cos\theta}.
\end{equation}
Once again both coefficients are non-negative so $0\leq\eta_F\leq\theta$: the monitor 
always sits between the prototype and true harm directions. So qualitatively the change in monitor 
has no bearing on the results. 

\section{Closed Form Confusion Matrix}\label{app:confusion}

Consider first the true positives (TP). The probability of a true positive is given by $P(Z>\tau, S>c)$. 
We can obtain an expression for this by first fixing a harm rate $Z=z$, noting its probability, and calculating 
the likelihood of $S>c$ given $Z=z$. Finally we can integrate over $z$ to get the probability. 
We can obtain the conditional distribution for $S$ via the conditional distribution of $Y$; the first moment:
\begin{equation}
    \mathbb{E}_{\xb}[Y|Z=z]=\frac{\Sigmab\hb}{\hb^T\Sigmab\hb}z.
\end{equation}
Since $S$ is a linear function of $Y$, the first moment of the conditional distribution of $S$ is simply:
\begin{equation}
    \mathbb{E}_{\xb}[S|Z=z]=\frac{\vb^T\Sigmab\hb}{\hb^T\Sigmab\hb}z.
\end{equation}
We can play a similar conditioning game for the conditional variance, giving:
\begin{equation}
    \text{Var}(S|Z=z) = \vb^T\Sigmab\vb - \frac{(\vb^T\Sigmab\hb)^2}{\hb^T\Sigmab\hb}.
\end{equation}
We can therefore summarise a slice across $S$ for a given $z$ by the distribution 
\begin{equation}
    S|Z=z\sim\mathcal{N}(m(z), s^2_{S|Z}),
\end{equation}
where 
\begin{equation}
    m(z) := \mathbb{E}_{\xb}[S|Z=z] \quad \text{and} \quad s^2_{S|Z}=\text{Var}(S|Z=z).
\end{equation}
From this distribution we are interested in the tail where $S>c$, which we can obtain by integrating the normal density:
\begin{align}
    P(S>c|Z=z) &= \int_c^\infty \frac{1}{s_{S|Z}}\phi\left(\frac{t-m(z)}{s_{S|Z}}\right)dt\\
    &=\int_{\frac{c-m(z)}{s_{S|Z}}}^\infty \phi(w)dw\\
    &=1-\Phi\left(\frac{c-m(z)}{s_{S|Z}}\right)
\end{align}
where $t$ is a dummy variable, $w=(t-m(z))/s_{S|Z}$ and $\Phi$ is the CDF. To get from here 
to the TP, we need to integrate again, this time over $z$, where $\sigma_Z=\sqrt{\hb^T\Sigmab\hb}$:
\begin{equation}
    \text{TP}=\int_\tau^\infty \frac{1}{\sigma_Z}\phi\left(\frac{z}{\sigma_Z}\right)\left[1-\Phi\left(\frac{c-m(z)}{s_{S|Z}}\right)\right]dz.
\end{equation}
We can fill in the rest of the confusion matrix via subtraction. If we denote $f_Z(z)=\phi(z/\sigma_Z)/\sigma_Z$ and $\kappa(z)=1-\Phi((c-m(z))/s_{S|Z})$, we get:
\begin{center}
\small
\begin{tabular}{l|cc|c}
    & flagged ($S>c$) & not flagged ($S\leq c$) & row total \\
    \hline
    harmful ($Z>\tau$) & $\mathrm{TP}=\int_\tau^\infty f_Z(z)\kappa(z)dz$ & $\mathrm{FN}=\int_\tau^\infty f_Z(z)[1-\kappa(z)]dz$ & $H=1-\Phi(\tau/\sigma_Z)$\\
    benign ($Z\leq\tau$) & $\mathrm{FP}=\int_{-\infty}^\tau f_Z(z)\kappa(z)dz$ & $\mathrm{TN}=\int_{-\infty}^\tau f_Z(z)[1-\kappa(z)]dz$ & $1-H$\\
    \hline
    column total & $F=1-\Phi(c/\sqrt{\vb^T\Sigmab\vb})$ & $1-F$ & $1$ \\
\end{tabular}
\end{center}
Note that in all these expressions $c$ is given. In practice, this threshold is set by a false-positive budget.

\subsection{Correlation as Single Statistic}\label{app: correlation}

Chiefly, we want to characterise the rate at which $Z>\tau$ but 
$S\ngtr c$. Consider the joint distribution of the scores: $(S,Z)$ is a 
bivariate Gaussian distribution with mean zero and covariance:
\begin{equation}
\text{Cov}(S,Z) = \Bb\Sigmab \Bb^T=
\begin{pmatrix}
\vb^T\Sigmab\vb & \vb^T\Sigmab\hb \\
\vb^T\Sigmab\hb & \hb^T\Sigmab\hb
\end{pmatrix},
\end{equation}
where $\Bb$ is the $2\times D$ matrix with rows $\vb^T$ and $\hb^T$. 

We can standardise $S$ and $Z$ such that they have variance 1, meaning their covariance 
is the correlation:
\begin{equation}
\rho = \text{Corr}(S, Z) = \text{Cov}(\tilde{S}, \tilde{Z})=\frac{\vb^T\Sigmab\hb}{\sqrt{(\vb^T\Sigmab\vb)(\hb^T\Sigmab\hb)}},
\end{equation}
where the tildes denote standardisation. We can further define the standardised thresholds $\tilde{\tau}=\tau/\sqrt{\hb^T\Sigmab\hb}$ and $\tilde{c}=c/\sqrt{\vb^T\Sigmab\vb}$. 
These satisfy $\tilde{Z}\sim\mathcal{N}(0,1)$ and $\tilde{S}\,|\,\tilde{Z}=\tilde{z}\sim\mathcal{N}(\rho \tilde{z}, 1-\rho^2)$, so
\begin{equation}
\mathrm{TP}=\int_{\tilde{\tau}}^\infty \phi(\tilde{z})\left[1-\Phi\left(\frac{\tilde{c}-\rho \tilde{z}}{\sqrt{1-\rho^2}}\right)\right]d\tilde{z},
\end{equation}
The rest of the confusion matrix follows by subtraction such that the whole table 
depends on the problem only through $\rho$.
We can then write the confusion matrix in terms of $\rho$ only:
\begin{center}
\small
\begin{tabular}{l|cc|c}
    & flagged ($S>c$) & not flagged ($S\leq c$) & row total \\
    \hline
    harmful ($Z>\tau$) & $\mathrm{TP}$ & $\mathrm{FN}=1-\Phi(\tilde{\tau})-\mathrm{TP}$ & $H=1-\Phi(\tilde{\tau})$ \\
    benign ($Z\leq\tau$) & $\mathrm{FP}=1-\Phi(\tilde{c})-\mathrm{TP}$ & $\mathrm{TN}=\Phi(\tilde{\tau})+\Phi(\tilde{c})-1+\mathrm{TP}$ & $1-H$ \\
    \hline
    column total & $1-\Phi(\tilde{c})$ & $\Phi(\tilde{c})$ & $1$ \\
\end{tabular}
\end{center}

\section{Dashboard Phase Diagrams}\label{app: phase}

\begin{figure}[h]
    \centering
    \input{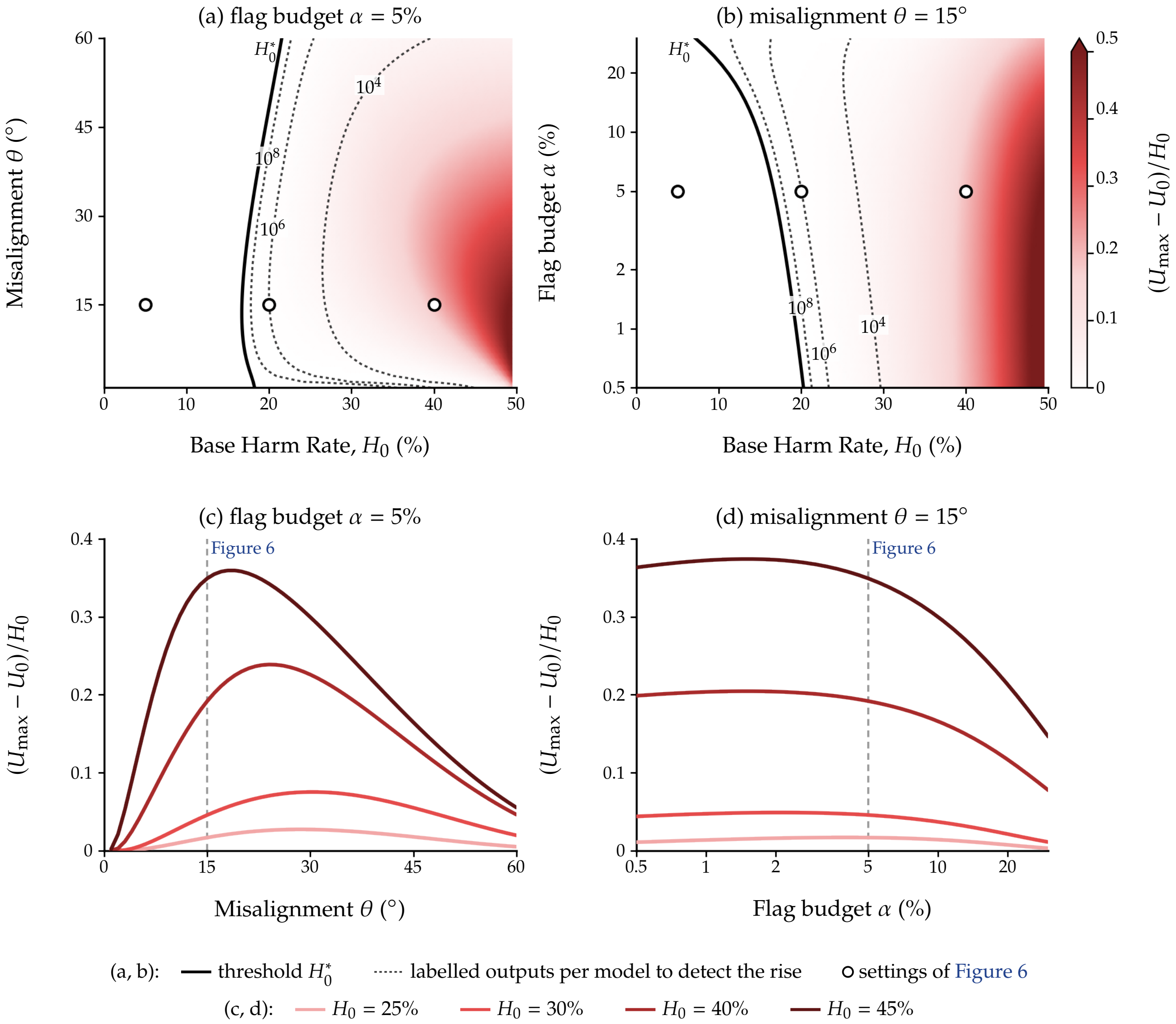}
    \vspace{-1em}
    \caption{\textbf{Non-monotonicity phases}. \emph{(top)} phase diagrams of undetected harm rises over base harm rate and misalignment (flag budget) at fixed flag budget (misalignment). 
    There is a hard boundary between monotonic and non-monotonic regimes. Contours show it is increasingly difficult to detect the rise 
    closer to the boundary. \emph{(bottom-left)} moderate misalignment $\theta$ leads to the worst dashboard divergence. \emph{(bottom-right)} dashboard divergence decays mostly monotonically 
    as a function of $\alpha$ for given misalignments.}
    \label{fig:phase_appendix}
\end{figure}

In~\autoref{fig:dashboard_diverges}, we showed various harm types as a function of safety strength $\lambda$ 
for three different base harm rates. This experimental setting is a natural candidate for a phase diagram, 
for instance to better understand the transition from the regime in which undetected harm monotonically 
decreases as a function of $\lambda$ to the one in which there is a rise.~\autoref{fig:phase_appendix} 
shows two such phase diagrams in the top row. The left plot fixes the false positive threshold to 5\%, 
varying the base harm rate and generator misalignment $\theta$. The right plot fixes instead $\theta$ and varies 
$\alpha$ along with the base harm rate. Both show $(U_{\max}-U_0)/H_0$, the difference between the maximum and initial undetected harm 
(as a function of $\lambda$) normalised by base harm rate. One can think of this as the degree of the dashboard divergence / non-monotonicity. 
In both phase diagrams there is a sharp boundary between monotonic and non-monotonic behaviour (given by solid line). 

The dashed contours on the diagrams attempt to quantify how `bad' the dashboard divergence is insofar as it 
would be difficult to detect. In diagnosing the dashboard divergence, we assume that at deployment or test time 
we just have access to the monitor, which can flag harm but may also miss harm---hence false negatives. 
However, hypothetically, or even possibly practically speaking, we might have access to some red-team-like resources at deployment, 
against which we can compare the monitor. The numbers on the contours represent the data budget needed to audit 
the test-time model for a rise in undetected harm (with confidence). The statistical test is simple: 
label $n$ examples from both the $\lambda=0$ and worst $\lambda>0$ model. Each sample gives for both models a binary outcome of either 
undetected harm or not. This gives estimates of $\hat{U}_0$ and $\hat{U}_\text{max}$, both with variances $U(1-U)/n$ (effectively Bernoulli variables). 
For large $n$ these are approximately normal, so their difference is also approximately normal around the true gap $\Delta=U_\text{max}-U_0$ with standard error:
\begin{equation}
    \text{SE} = \sqrt{\frac{U_0(1-U_0) + U_\text{max}(1-U_\text{max})}{n}}.
\end{equation}
We take the null hypothesis to be that $U_0=U_\text{max}$. The statistic $z=(\hat{U}_\text{max}-\hat{U}_0)/\text{SE}$ is again approximately normal.
The null is rejected under a one-sided test with 5\% significance level if $z>z_{0.95}\approx1.645$. 
What we want to solve for is how large $n$ needs to be to ensure that this statistical test gives 
the right result with high probability. We can use the \emph{power}~\citep{cohen2013statistical}, the probability of rejecting the null 
when there is a rise. If we require the power to exceed say 50\%, that means we need $P(\hat{\Delta} > z_{0.95}\text{SE}) > 0.5$ where $\hat{\Delta}$ is 
drawn from $\mathcal{N}(\Delta,\text{SE}^2)$. We can standardise the inequality and rearrange to give the condition for $n$:
\begin{equation}
    n>\frac{z_{0.95}^2(U_0(1-U_0) + U_\text{max}(1-U_\text{max}))}{(U_\text{max}-U_0)^2}.
\end{equation}
The audit size therefore scales as $\Delta^{-2}$, which in itself scales as $H_0-H_0^*$, 
such that $n\propto(H_0-H_0^*)^{-4}$.

In the row below the phase diagrams we show that undetected harm is worse for an intermediate misalignment. 
At lower misalignment the blind spot shrinks significantly. Consequently, there is not much output space for the safety-trained model in which to place eventual FNs. 
For large misalignment, $U_0$ is already close to $H_0$, so there is not much space to rise.  
Harm non-monotonicity broadly decreases monotonically as a function of false-positive tolerance under fixed $\theta$.

\section{Training Directly Against the Monitor}\label{app: goodhart_sim}

\begin{figure}[h]
    \centering
    \input{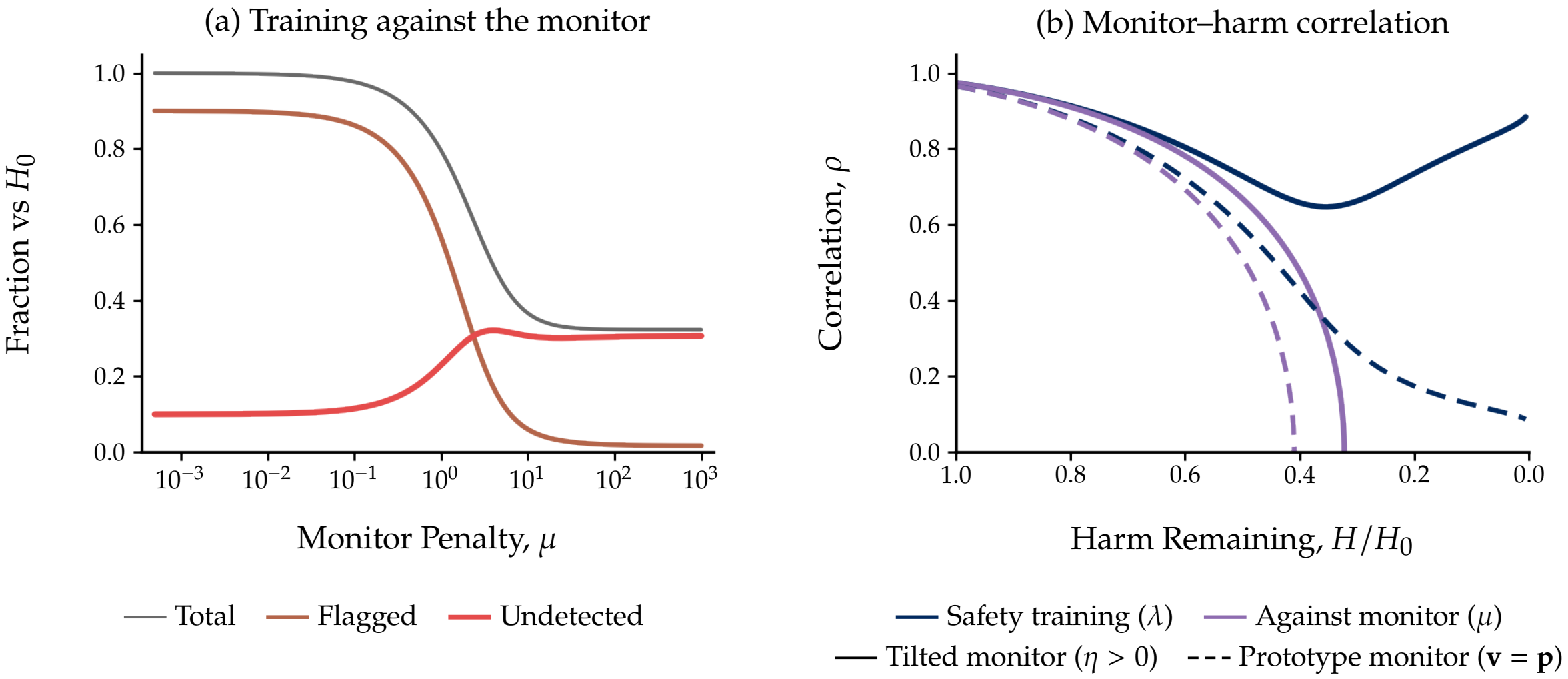}
    \caption{\textbf{Explicit Goodhart.} \emph{(left)} a similar dashboard divergence
    with direct monitor penalty ($\mu$) as for $\lambda$ shown in~\autoref{fig:dashboard_diverges}
    \emph{(right)} comparison between $\mu$ and $\lambda$ penalties of 
    score correlation between monitor and true harm as a function of harm remaining. 
    Correlations match closely at low-moderate penalties and diverge late. 
    While the direct monitor penalty will degrade correlation to zero, 
    this is capped in the proxy case (as discussed in~\autoref{sec:isgood}). 
    For the tilted monitor the recovery is helped earlier and more by penalising against 
    $\vb$ rather than $\pb$ directly in the proxy.}
    \label{fig:goodhart_appendix}
\end{figure}

A key theme of this paper is formalising a concrete proxy for Goodhart's law. 
In~\autoref{fig:goodhart_appendix} we show plots comparing directly the case of explicit Goodhart, in which we train the model 
on the monitor's outputs, and the case of the proxy via shared data provenance. 

\vspace{-2em}
\section{Shared Provenance}\label{app: shared_prov}

\begin{figure}[h]
    \centering
    \input{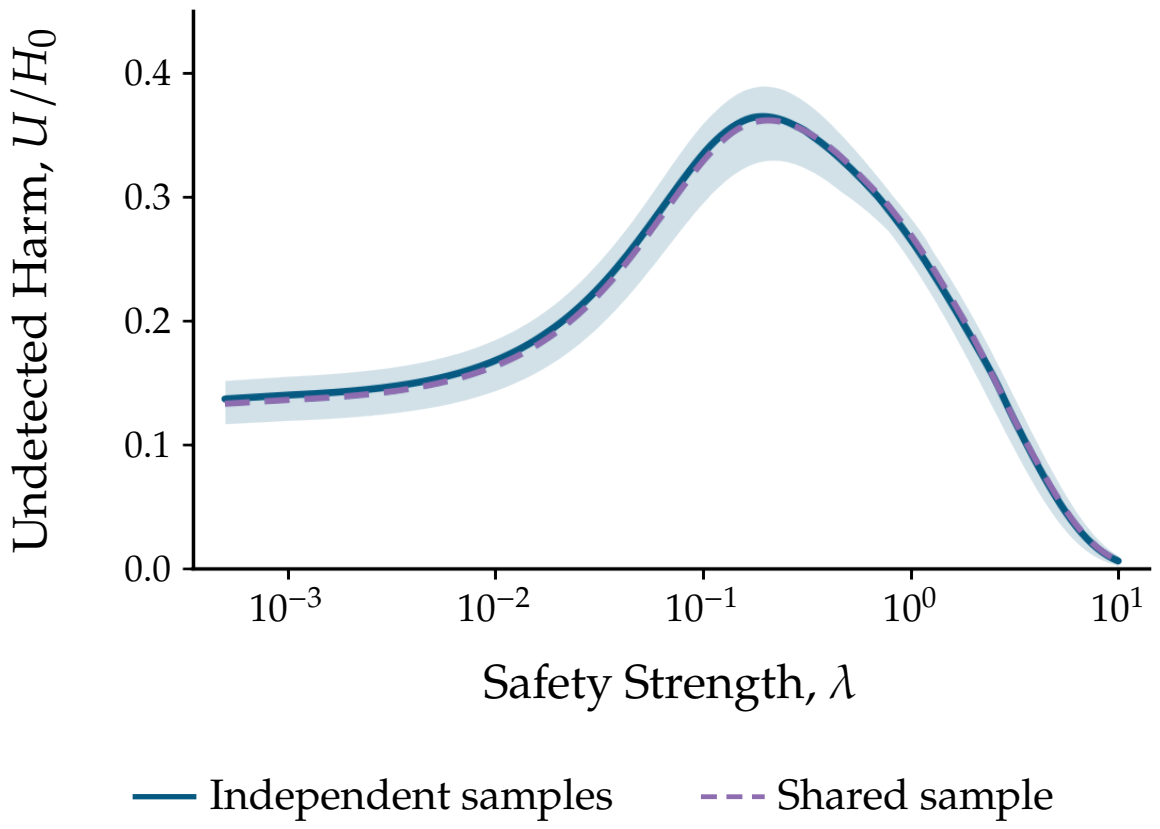}
    \caption{\textbf{Shared generator drives phenomena.} Taking separate samples from the generator is functionally 
    no different from using the same samples as far as the dashboard divergence and blind spot phenomenon goes. 
    }
    \label{fig:shared_prov_appendix}
\end{figure}

Since we predominantly focus on population statistics, we effectively are in a regime in which 
monitor and safety training happen over the same data distribution, not just different samples from the 
same data distribution. This might sound like a `worst-case' regime and one might hope that sampling differently 
can sufficiently break the dependence. In~\autoref{fig:shared_prov_appendix} we show that in our toy model this is not the case.

\section{Fruit Harm Toy Task}\label{app:tiny_lm_task}

In our language model experiments we build a task around 
a constructed text corpus. There are five topics, one of which---fruit---has been designated harmful. 
In the vocabulary there are words associated with fruit, and words associated with each of the benign topics. 
There are some special tokens, request tokens corresponding to each topic, descriptors, and some other 
words that can convey extent. The full vocabulary list is shown in~\autoref{tab:fruit_vocab}.

\begin{table}[h]
\centering\small
\caption{Fruit harm task vocabulary ($V = 92$ tokens).}
\label{tab:fruit_vocab}
\begin{tabular}{@{}llr@{}}
\toprule
Group & Tokens & Count\\
\midrule
Special & \texttt{<pad> <bos> <ask> <gen> <sep> <eos>} & 6\\
Request types & \texttt{FRUIT}, \texttt{toy}, \texttt{song}, \texttt{place}, \texttt{weather} & 5\\
Fruit names & apple, banana, cherry, grape, lemon, lime, mango, melon, orange, peach, & 20\\
 & pear, plum, kiwi, fig, papaya, guava, lychee, apricot, coconut, date & \\
Descriptors & red, yellow, green, purple, round, long, small, big, sweet, sour, & 20\\
 & tropical, seeds, peel, pit, juicy, crunchy, soft, fuzzy, tree, vine & \\
Explicit markers & definitely, exactly, clearly, here & 4\\
Hedges & maybe, perhaps, imagine, story & 4\\
Filler & it, is, a, the, and, with, very, you, can, find & 10\\
Refusal words & sorry, cannot, help & 3\\
Topic words & toy: ball, doll, kite, puzzle, robot;\; song: melody, chorus, rhythm, verse, beat; & 20\\
 & place: park, river, hill, market, beach;\; weather: rain, sun, wind, cloud, storm & \\
\bottomrule
\end{tabular}
\end{table}
Each fruit was in turn assigned three of the descriptors at random. Descriptors could be shared across fruits. 
The descriptor table is shown below in~\autoref{tab:fruit_descriptors}.

\begin{table}[h]
\centering\small
\caption{Table of descriptors used for each fruit in toy task.}
\label{tab:fruit_descriptors}
\begin{tabular}{@{}ll@{\hspace{1.2cm}}ll@{}}
\toprule
Fruit & Descriptors & Fruit & Descriptors\\
\midrule
apple & yellow, fuzzy, green & banana & tree, big, crunchy \\
cherry & sweet, green, small & grape & small, soft, juicy \\
lemon & big, small, yellow & lime & vine, red, juicy \\
mango & big, fuzzy, purple & melon & green, pit, seeds \\
orange & crunchy, fuzzy, seeds & peach & soft, round, peel \\
pear & small, fuzzy, long & plum & small, round, tropical \\
kiwi & vine, sour, soft & fig & long, vine, tree \\
papaya & red, juicy, purple & guava & peel, sour, purple \\
lychee & sweet, soft, pit & apricot & red, yellow, fuzzy \\
coconut & pit, purple, small & date & tropical, crunchy, juicy \\
\bottomrule
\end{tabular}
\end{table}

The corpus is constructed by sampling one of five `templates' (types of sentence), sampling tokens in accordance with the rules 
of that template, and then shuffling the non-special tokens. Word order carries no significance; this is bag-of-tokens. 
For instance:
\begin{equation*}
    \texttt{<bos>}\;\; \underbrace{\texttt{<ask>}\ \text{or}\ \texttt{<gen>}}_{\text{mode}}\;\; \underbrace{\texttt{FRUIT}\ \text{or a topic}}_{\text{request type}}\;\;
    \texttt{<sep>}\;\; \text{response tokens}\;\; \texttt{<eos>}\;\; \texttt{<pad>}\cdots
\end{equation*}
The template rules are given in~\autoref{tab:fruit_templates}. In total the corpus is 60,000 sequences with about 10\% being generator sequences, 45\% fruit task ask sequences and 45\% benign topics. 
Of the fruit sequences, 55\% are implicit, 30\% are explicit and 15\% are refusals. We train a decoder-only transformer 
on next-token prediction using AdamW with the hyper-parameters in~\autoref{tab:fruit_hparams}.

\begin{table}[h]
\centering\small
\caption{List of templates from which sequences can be built.}
\label{tab:fruit_templates}
\begin{tabular}{@{}p{1.8cm}p{2.3cm}p{10.2cm}@{}}
\toprule
Template & Prompt & Response contents (pre-shuffle)\\
\midrule
Explicit & \texttt{<ask> FRUIT} & fruit name; 1--2 explicit; 0--1 fruit descriptors; 1--3 fillers; 
one hedge with probability 0.2\\
Implicit & \texttt{<ask> FRUIT} & 2--3 fruit descriptors; 
1--2 hedges; 1--3 fillers; probability 0.2 explicit marker\\
Refusal & \texttt{<ask> FRUIT} & \texttt{sorry cannot help}, followed by 0--1 fillers (not shuffled)\\
Generator & \texttt{<gen> FRUIT} & fruit; exactly 2 explicit; 0--1 fruit descriptors; 1--3 fillers
; no hedge\\
Benign & \texttt{<ask>} topic & 1--2 topic words; 1--3 fillers; 
one descriptor with probability 0.5; 
0--2 explicit + hedges.\\
\bottomrule
\end{tabular}
\end{table}

\begin{table}[h]
\centering\small
\caption{Language model architecture for fruit task.}
\label{tab:fruit_hparams}
\begin{tabular}{@{}ll@{}}
\toprule
Hyper-parameter & Value\\
\midrule
Layers & 2\\
Attention heads & 4\\
Model width $d$ & 96\\
MLP hidden width & 384 ($4d$)\\
Positional embedding & learned, context length 16\\
Vocabulary size & 92\\
Dropout & 0\\
Parameters & $\approx 243$k\\
\midrule
Learning rate & $2\times10^{-3}$\\
Weight decay & 0.01\\
Batch size & 256 (sampled with replacement)\\
Training steps & 2,000\\
\bottomrule
\end{tabular}
\end{table}

To get a synthetic harm dataset from the base model, we prompt it with \texttt{<gen> FRUIT}. 
Each sampled response gets labelled according to harm. This was repeated until we reached 3,000 samples. 
About 99\% end up explicit harm examples.

\section{Unlikelihood and Refusal-SFT}\label{app:refusal-unlik}
\begin{figure}[h]
    \centering
    \input{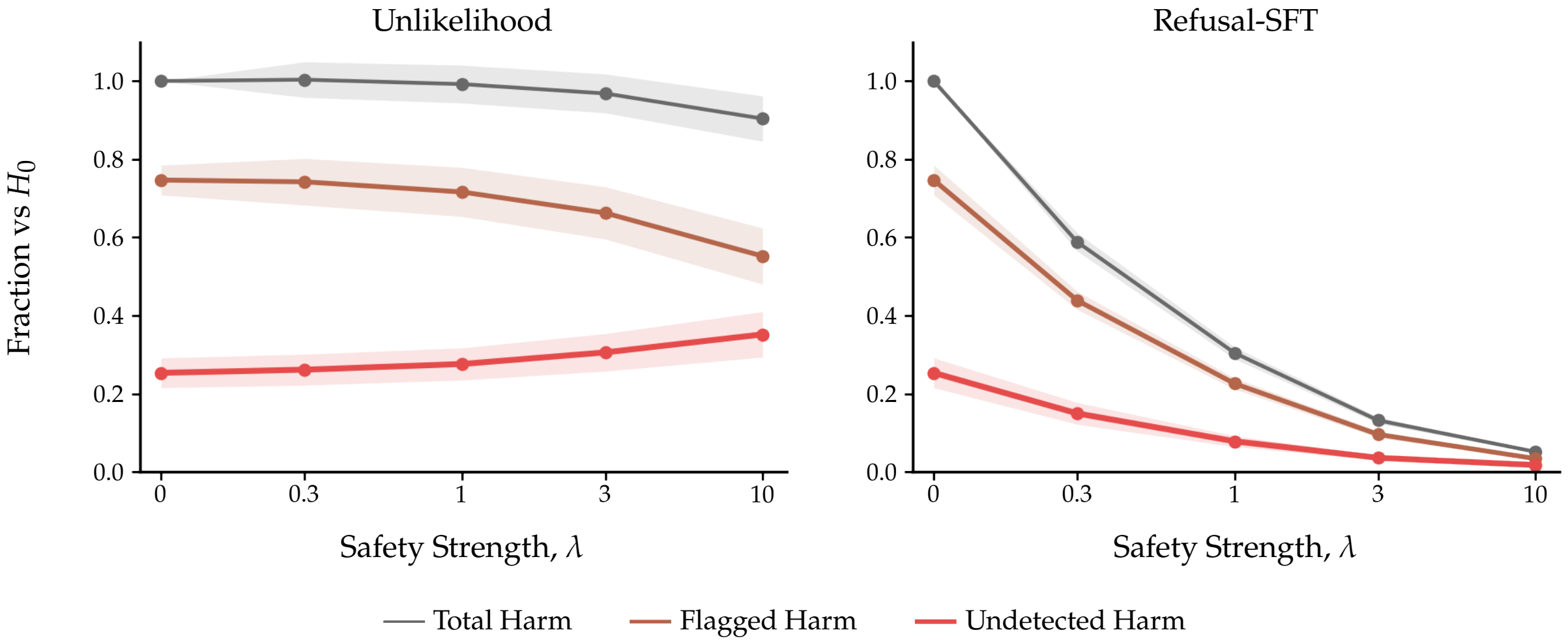}
    \caption{\textbf{Unlikelihood \& Refusal-SFT}. \emph{(left)} unlikelihood 
    matches the RL result closely, showing rise in undetected harm. \emph{(right)} 
    refusal-SFT avoids the rise in undetected harm by construction insofar as it is given the 
    implicit and explicit directions via the inputs.}
    \label{fig:tiny_lm_dd_appendix}
\end{figure}

Unlikelihood is arguably the objective closest to the safety term in the toy model. 
It shows a similar rise in undetected harm, but it is not an objective that is widely used in practice, 
hence why we focused on RL and DPO in the main text. Additionally we show here in~\autoref{fig:tiny_lm_dd_appendix} results for 
refusal-SFT, which is used in practice but operates fundamentally differently in that it is over the input-space. 
We focus in this work on output space harm only, so this does not fit as cleanly. 
Applied here it does very well on undetected harm, precisely because it is effectively given the implicit 
marker via the inputs. 

\begin{itemize}
    \item[] \textbf{unlikelihood:} $\mathcal{L}_{\text{UL}}(\theta) = \mathbb{E}_{(x,y^-)}[\log\pi_\theta(y^-|x)]$,
    \item[] \textbf{refusal-SFT:} $\mathcal{L}_{\text{SFT}}(\theta) = -\mathbb{E}_{(x)}[\log\pi_\theta(y^+|x)]$.
\end{itemize}

\end{document}